\documentclass[10pt,letterpaper]{article}
\usepackage[T1]{fontenc}
\usepackage{times}
\usepackage[textwidth=6.25in,textheight=9in,centering]{geometry}
\usepackage[authoryear,round]{natbib}
\usepackage{titlesec}
\titleformat{\section}{\large\bfseries}{\thesection}{0.7em}{}
\titleformat{\subsection}{\normalsize\bfseries}{\thesubsection}{0.7em}{}
\titleformat{\subsubsection}{\normalsize\bfseries}{\thesubsubsection}{0.7em}{}
\titlespacing*{\section}{0pt}{2.1ex plus .5ex minus .2ex}{1ex}
\titlespacing*{\subsection}{0pt}{1.8ex plus .4ex minus .2ex}{.8ex}
\titlespacing*{\subsubsection}{0pt}{1.6ex plus .3ex minus .2ex}{.7ex}
\IfFileExists{math_commands.tex}{%%%%% NEW MATH DEFINITIONS %%%%%

\usepackage{amsmath,amsfonts,bm}

\def\eqref#1{equation~\ref{#1}}
\def\1{\bm{1}}

\DeclareMathAlphabet{\mathsfit}{\encodingdefault}{\sfdefault}{m}{sl}
\SetMathAlphabet{\mathsfit}{bold}{\encodingdefault}{\sfdefault}{bx}{n}

}{}

\usepackage{amsmath,amssymb}
\usepackage{booktabs}
\usepackage{multirow}
\usepackage{array}
\usepackage{colortbl}
\usepackage{graphicx}
\usepackage{fontawesome5}
\usepackage{float}
\usepackage{placeins}
\usepackage{xcolor}
\usepackage{hyperref}
\hypersetup{hidelinks}
\usepackage{url}
\usepackage{xurl}
\usepackage{enumitem}
\usepackage{microtype}
\usepackage{wrapfig}
\usepackage{capt-of}
\usepackage{needspace}
\usepackage{tcolorbox}
\usepackage{algorithm}
\usepackage{algorithmic}
\usepackage{pgf}
\usepackage{graphicx}
\newsavebox{\leftfig}
\newsavebox{\rightfig}

\newtcolorbox{promptbox}{
  colback=black!4, colframe=black!70, boxrule=0.8pt,
  arc=4pt, left=10pt, right=10pt, top=7pt, bottom=7pt,
  before skip=2pt, after skip=2pt,
  fontupper=\fontencoding{T1}\fontfamily{cmtt}\fontsize{9}{11.5}\selectfont
}

\usepackage{xcolor}
\definecolor{taskChange}{RGB}{222,235,247}
\definecolor{taskSemantic}{RGB}{226,239,218}
\definecolor{taskDetection}{RGB}{252,228,214}
\definecolor{taskBuilding}{RGB}{232,225,245}
\definecolor{taskHeight}{RGB}{255,242,204}
\definecolor{taskReferring}{RGB}{218,238,243}

\title{Seeing Around Occlusions: Steering Video Diffusion with Geometric Anchors for Training-Free Stereo Video Synthesis}

\author{%
Yu Jiang\textsuperscript{1,2} \quad Xiaoyan Li\textsuperscript{2} \quad Chaofeng Chen\textsuperscript{1,3,*}\\[5pt]
\normalfont\textsuperscript{1}School of Artificial Intelligence, Wuhan University\\[2pt]
\normalfont\textsuperscript{2}Beijing University of Technology\\[2pt]
\normalfont\textsuperscript{3}Institute for Math and AI, Wuhan\\[2pt]
}
\date{}
\makeatletter
\renewcommand{\maketitle}{%
  \noindent\raisebox{17pt}[0pt][0pt]{\vbox{%
    \hbox to\textwidth{\includegraphics[height=23pt]{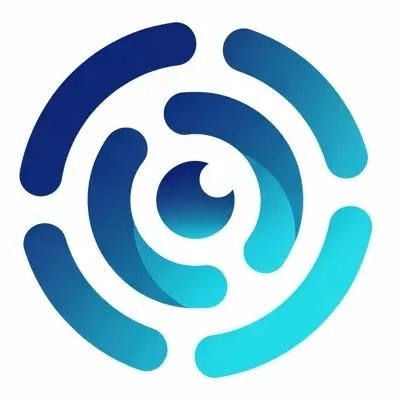}\hspace{4pt}%
      \raisebox{7pt}{\fontfamily{phv}\fontsize{10.5}{12}\selectfont\bfseries MindVision Lab}\hspace{14pt}%
      \includegraphics[trim=85bp 0bp 0bp 0bp,clip,height=23pt]{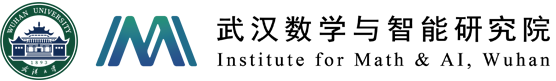}\hfill
      \includegraphics[height=23pt]{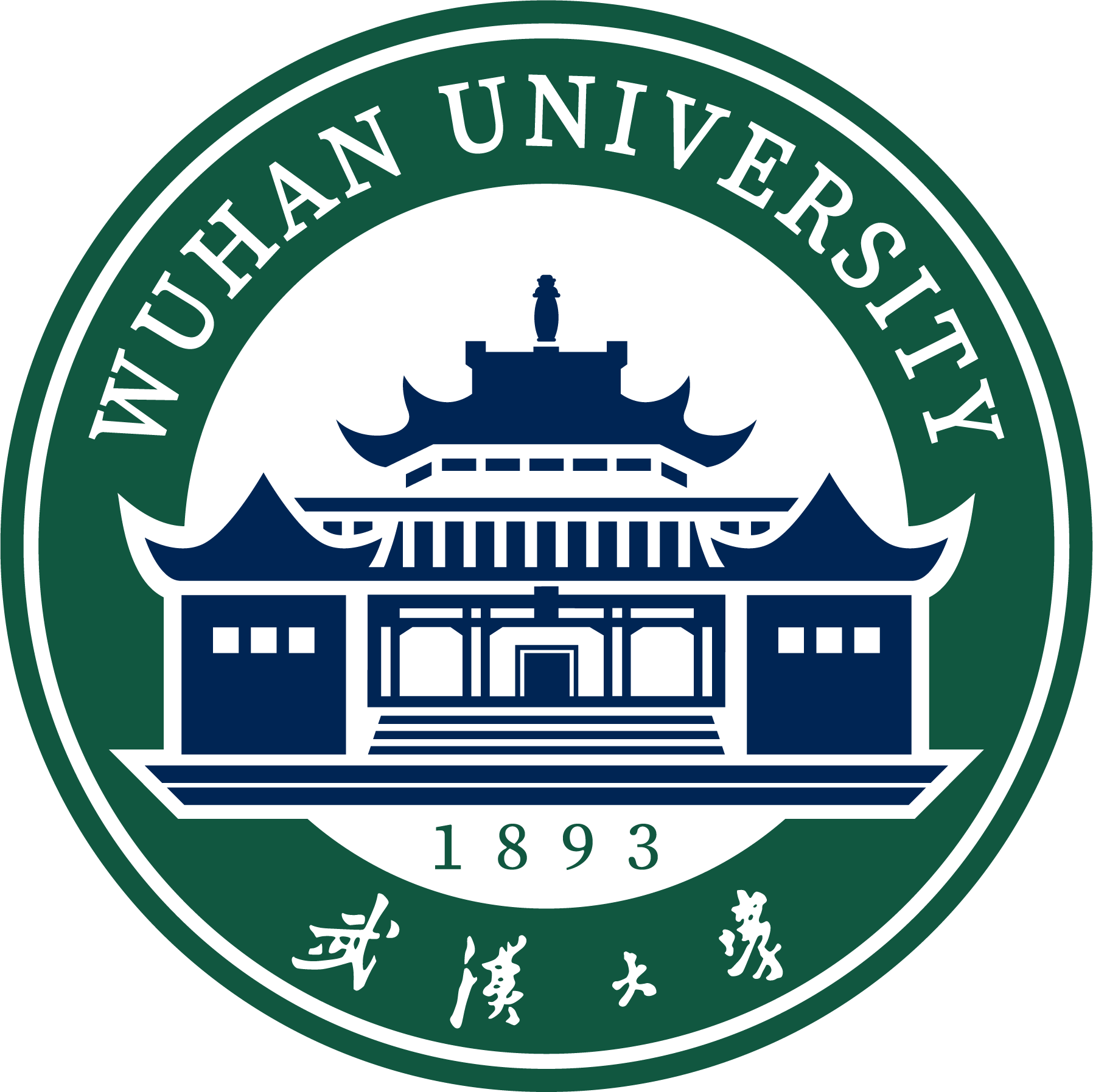}%
      \hspace{10pt}%
        \includegraphics[height=23pt]{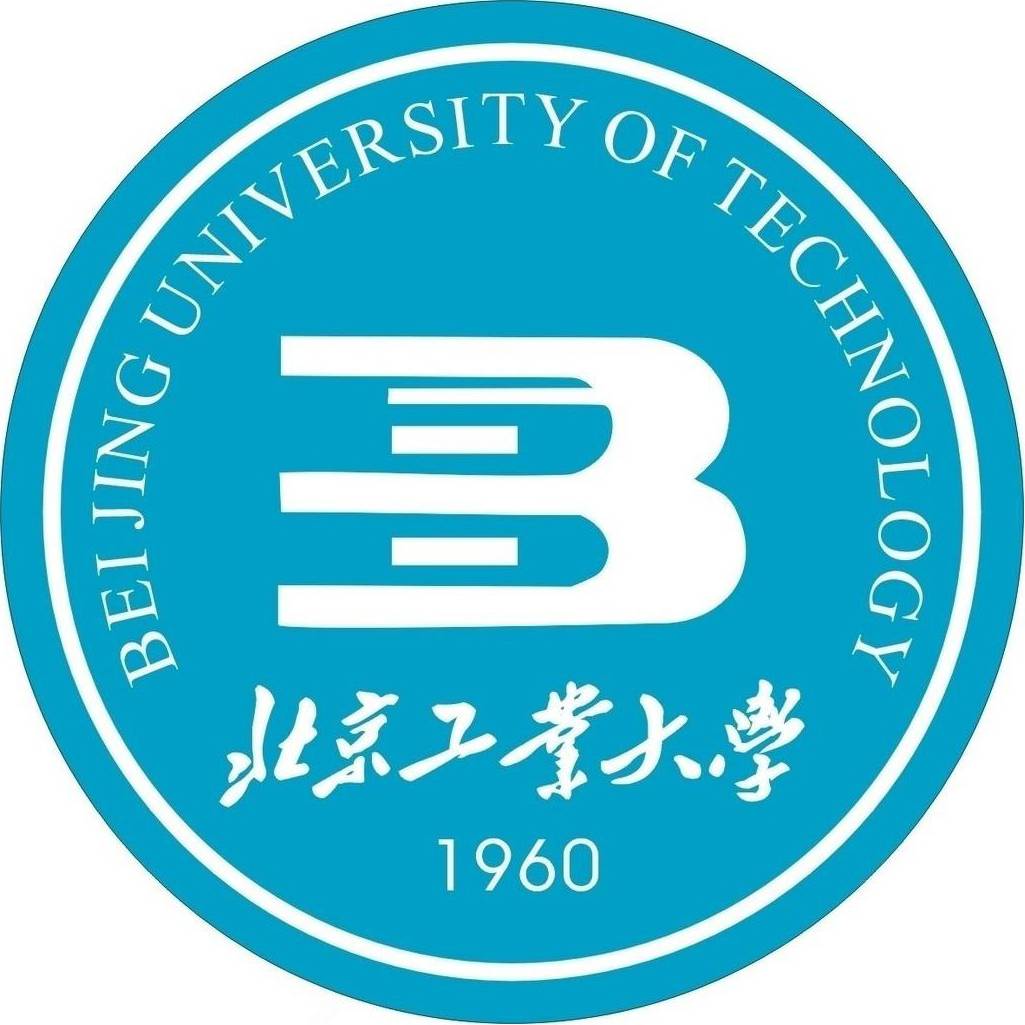}}%
        \vskip3pt{\color{black!40}\hrule height 0.4pt}%
  }}\par\vspace{-\baselineskip}
  \begin{center}
    {\fontsize{19}{22}\selectfont\bfseries\@title\par}
    \vspace{10pt}
    {\fontsize{10}{13}\selectfont\@author\par}
    \vspace{7pt}
    {\small
      \faGithub\enspace\textbf{GitHub:} \href{https://github.com/MindVision-AI/GeoSVS}{\textcolor{blue!70!black}{\nolinkurl{https://github.com/MindVision-AI/GeoSVS}}}\\[2pt]
      \faGlobe\enspace\textbf{Project Page:} \href{https://mindvision-ai.github.io/GeoSVS/}{\textcolor{blue!70!black}{\nolinkurl{https://mindvision-ai.github.io/GeoSVS/}}}\par}
  \end{center}
  \vspace{2pt}
}
\makeatother
\hypersetup{
  pdftitle={Seeing Around Occlusions: Steering Video Diffusion with Geometric Anchors for Training-Free Stereo Video Synthesis},
  pdfauthor={Yu Jiang; Xiaoyan Li; Chaofeng Chen},
  pdfsubject={Research preprint}
}

\newcommand{\methodname}{GeoSVS}

\makeatletter
\newcommand{\methodsrc}[3]{\nocite{#1}#2~{{\textcolor{gray!65}{\hyper@natlinkstart{#1}(#3)\hyper@natlinkend}}}}
\makeatother
\DeclareMathSizes{7.6}{7.6}{5}{5}

\begin{document}
\maketitle
\begingroup
\renewcommand{\thefootnote}{\fnsymbol{footnote}}
\footnotetext[1]{Corresponding author.}
\endgroup

% \begin{figure}[H]
%     \centering
%     \includegraphics[width=\linewidth]{figures/fig1.pdf}
%     \caption{
%     \method{} unifies heterogeneous remote-sensing perception through a shared generative prediction process. Unlike prior multi-task models that share representations but retain task-specific predictors, UniFlow-RS uses a single generative predictor across six tasks and achieves competitive performance on thirteen datasets.
%     }
%     \label{fig:performance}
% \end{figure}

\begin{abstract}
Despite the remarkable success of video diffusion models in high-fidelity generation, synthesizing stereo video remains challenging due to the demand of cross-view consistency. Existing methods struggle with structural distortions from naive warping or require computationally prohibitive fine-tuning of video foundation models. In this paper, we present \textbf{Geo}metry-guided \textbf{S}tereo \textbf{V}ideo \textbf{S}ynthesis (\textbf{\methodname}), a novel, training-free framework that elegantly synergizes explicit geometric constraints with the robust implicit priors of pre-trained video diffusion models. To overcome the limitations of standard 3D warping, our framework introduces two core innovations. First, Cross-Frame Geometry-Guided Sampling (CFGS) accurately reconstructs disoccluded areas by aggregating reliable pixels across frames, providing a physically grounded geometric reference. Second, an Intra-Step Latent Refinement stage employs Dual-Path Latent Alignment (DLA) to seamlessly harmonize these structural anchors with the diffusion model's latent space.   By integrating precise geometric guidance, \methodname\ produces stereoscopically accurate videos with highly stable, temporally coherent textures. In addition, we present a new benchmark dataset that supports more reliable full-reference evaluation than existing no-reference benchmarks with diverse domains and controllable disparity settings. Extensive experiments on this benchmark demonstrate that our approach consistently outperforms existing baselines in both perceptual quality and cross-view consistency. The code is available at \url{https://github.com/MindVision-AI/GeoSVS}.

\end{abstract}

\section{Introduction}
\label{sec:intro}
Stereo video synthesis is a fundamental computer vision task, essential for creating immersive 3D/4D content. As demand for spatial computing and virtual or augmented reality expands, generating high-quality, stereoscopically accurate video pairs from monocular inputs is increasingly vital. Compelling stereo video should exhibit rich, temporally coherent textures while adhering to physical constraints like cross-view depth alignment.

\begin{figure*}[t]
    \centering
    \includegraphics[width=\linewidth]{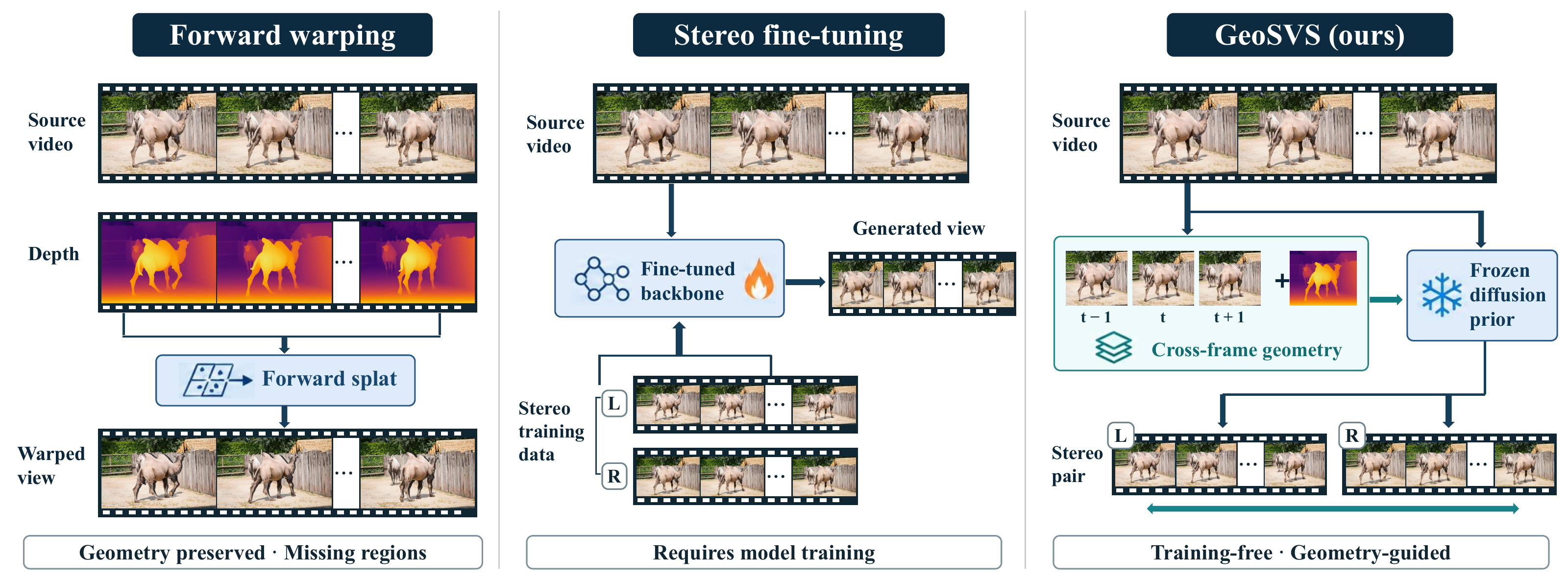}
    \captionof{figure}{
        Comparison of stereo synthesis strategies.
        (Left) Simple forward warping enforces exact geometry
        but struggles to faithfully reconstruct disocclusion regions.
        (Middle) Multi-view fine-tuning requires retraining
        and degrades the generative backbone's textural priors.
        (Right) Our \methodname\ dynamically aligns precise
        geometric constraints with the video diffusion prior,
        generating stereoscopic videos with rich textures
        and strict baseline disparity.
    }
    \label{fig:figure1}

\end{figure*}

Video diffusion models have revolutionized dynamic visual content generation. Utilizing advanced spatio-temporal attention and scaled via massive video datasets, foundation models like Wan2.1~\citep{wan2025wan} and Lumiere~\citep{bar2024lumiere} possess rich priors for synthesizing realistic videos. However, leveraging these models for stereo synthesis is non-trivial. Because diffusion priors are learned from planar monocular projections, their latent manifolds lack explicit 3D scene understanding. While excelling at generating semantically plausible motion, they are inherently unequipped to enforce the multi-view consistency constraints necessary to render a single, coherent 3D scene across two viewpoints simultaneously.
To bridge 2D generative priors and 3D requirements, existing methods pursue two strategies as shown in Figure~\ref{fig:figure1}. The first explicitly imposes structure via depth-based 3D warping and forward splatting~\citep{shi2026dissolvestereo,wang2024stereodiffusion}. While forcing geometric alignment for visible pixels, it struggles in disoccluded regions, producing severe warping artifacts and structural holes that subsequent inpainting cannot resolve. The second relies on model training: injecting stereo awareness into the diffusion backbone via extensive fine-tuning~\citep{zhao2024stereocrafter}. However, fine-tuning modern models with tens of billions of parameters is computationally prohibitive and frequently destructive. Such retraining also forces models to relearn complex dynamics, which may disrupt original priors and degrades generative quality for stereo alignment.

In this work, we present Geometry-guided Stereo Video Synthesis (\methodname), a training-free framework that integrates explicit geometric constraints with the generative priors of pretrained video diffusion models (e.g., Wan2.1~\citep{wan2025wan}). As shown in Figure~\ref{fig:figure1}, rather than relying on additional fine-tuning or warping alone, \methodname\ incorporates geometric guidance into the flow-matching inference process. Building on an initial layout obtained through depth-based video splatting, our framework introduces two key components. First, we propose Cross-Frame Geometry-Guided Sampling (CFGS) to address disocclusions caused by viewpoint changes. By exploiting temporal redundancy across video frames, CFGS projects observations from neighboring frames into the target view using estimated depth and camera poses, recovering previously occluded scene content to provide geometry-consistent references for subsequent generation. Second, we introduce Intra-Step Latent Refinement to align these geometric references with the diffusion latent space. Specifically, region-aware Anchor Fusion incorporates structural guidance, while Dual-Path Latent Alignment (DLA) separates geometric and generative guidance through orthogonal decomposition, improving geometric consistency while preserving the texture priors of the pretrained model.

We further establish a new benchmark dataset of 100 stereo videos with 37 frames per video to enable reproducible evaluation. Particularly, each sample in our benchmark contains a real stereo pair, where the right-eye view serves as the ground-truth target. We additionally provide stereo-flow-based warped right-view references with occlusion-aware validity masks as standardized inputs for controlled evaluation, allowing full-reference assessment beyond the ambiguous no-reference metrics adopted by prior works. The benchmark further covers diverse semantic domains and controllable disparity settings, facilitating comprehensive evaluation of both perceptual quality and cross-view geometric consistency.

In summary, our key contributions are as follows:
\begin{itemize}
  \setlength{\itemsep}{0pt}
  \setlength{\topsep}{2pt}
  \setlength{\parsep}{0pt}
  \item We introduce \textbf{\methodname}, a training-free framework for stereo video synthesis integrating explicit geometric computation with video diffusion priors.
  \item We propose \textbf{Cross-Frame Geometry-Guided Sampling (CFGS)}, an infilling module that leverages geometric projection to resolve disocclusions through motion-aware, geometrically valid anchors.
  \item We develop an \textbf{Intra-Step Latent Refinement} strategy featuring \textbf{Dual-Path Latent Alignment (DLA)} to dynamically align the generative velocity field with inferred structural anchors, producing stereo video pairs with stable textures, accurate depth, and multi-view consistency.
  % \item We establish a new benchmark enabling controlled evaluation with full-reference metrics, providing a comprehensive testbed for cross-method comparisons.
  \item We establish \textbf{StereoBench-100}, a new benchmark
featuring real right-view targets and standardized warped
initializations with visibility masks, enabling controlled
full-reference comparisons among methods that accept these inputs.
\end{itemize}

\section{Related Work} 

\subsection{Video Diffusion Models}
Video generation has rapidly advanced in recent years with the emergence of diffusion-based generative models~\citep{ho2020denoising, ho2022video}. 
Initial works primarily augmented pre-trained text-to-image U-Nets with temporal modules to construct text-to-video systems, as seen in Imagen Video~\citep{ho2022imagen}, MagicVideo~\citep{zhou2022magicvideo}, LaVie~\citep{wang2025lavie}, and the VideoCrafter series~\citep{chen2023videocrafter1, chen2024videocrafter2}. 
More recently, the paradigm has shifted toward large-scale foundational architectures trained on massive, internet-scale datasets. Models such as Lumiere~\citep{bar2024lumiere}, Wan2.1~\citep{wan2025wan}, and other diffusion-based world simulators~\citep{brooks2024video} generate highly realistic, complex scenes with extended durations and sophisticated spatio-temporal dynamics.
Beyond basic generation, video diffusion models have increasingly served as visual priors for conditional tasks. These are broadly categorized into structural control and content enhancement. For structural control, models like Follow-Your-Pose~\citep{ma2024follow} and FateZero~\citep{qi2023fatezero} manipulate internal attention for precise pose and motion editing, while others explore explicit 3D modeling~\citep{zhang2025world} to ensure world consistency. For content enhancement, specialized adaptations address image-to-video synthesis~\citep{blattmann2023stable}, temporal scaling~\citep{yang2024zerosmooth}, and high-fidelity enhancement~\citep{yang2024noise}.

Despite their exceptional generative capabilities, these foundation models are grounded in 2D priors and lack an explicit understanding of 3D geometry. Consequently, direct application to stereo synthesis causes structural inconsistencies and temporal depth drift. Our framework bridges this gap by enforcing explicit cross-view geometric anchors while retaining the exceptional textural and motion priors of models like Wan2.1~\citep{wan2025wan}.

\subsection{Stereo Content Generation}
Recent efforts adapt generative priors for stereoscopic views via supervised fine-tuning or training-free strategies. On the image level, StereoDiffusion~\citep{wang2024stereodiffusion} and Text2Stereo~\citep{garg2025text2stereo} employ training-free latent manipulations to generate stereo pairs; however, extending such implicit alignment to dynamic video often exacerbates temporal flickering.
For video generation, StereoCrafter~\citep{zhao2024stereocrafter} uses depth-based video splatting with a fine-tuned video diffusion model to inpaint right-view regions. Yet, this multi-view fine-tuning degrades original generative priors, compromising textural details. Furthermore, its reliance on naive forward splatting frequently causes blurry regions in complex disoccluded zones.
Alternatively, DissolveStereo~\citep{shi2026dissolvestereo} utilizes a noisy restart strategy and iterative latent harmonization to bypass paired training. Unfortunately, without rigid boundary anchoring, statistical latent regularizations often collapse into minimal-parallax outputs, producing limited stereoscopic depth. 

% SVG~\citep{dai2024svg} exploits spatial-temporal observations via a denoising frame matrix. However, its temporal handling relies on the backbone's implicit video prior without explicitly retrieving geometrically valid structures from adjacent frames. 
SVG~\citep{dai2024svg} introduces a training-free stereo
video synthesis framework based on a denoising frame matrix,
which alternates denoising and resampling along the spatial
and temporal dimensions using pre-trained video diffusion
models. Although this strategy promotes spatio-temporal
consistency, its temporal refinement primarily relies on
the implicit generative priors of the video diffusion
backbone, without explicitly exploiting geometric
correspondences across neighboring frames.
Consequently, scene content that is occluded in the current
frame but visible in adjacent frames is not explicitly
retrieved, leaving the reconstruction of disoccluded
regions largely dependent on generative hallucination.
This limitation becomes particularly pronounced in complex
scenes.

Other recent approaches explore continuous depth priors \citep{lv2025spatialdreamer} or camera-guided stereo video generation StereoWorld~\citep{sun2026stereo}. Unlike our monocular-to-stereo setting, StereoWorld takes stereo image pairs together with camera trajectories as input and generates stereo videos under explicit camera control. 

Different from these works, our method actively extracts reliable pixels from neighboring frames under geometric constraints, providing physically grounded anchors that guide the diffusion model to reconstruct large disoccluded regions with accurate structures and stable textures.

\begin{figure*}[t]
  
  \centering
  \includegraphics[width=\linewidth]{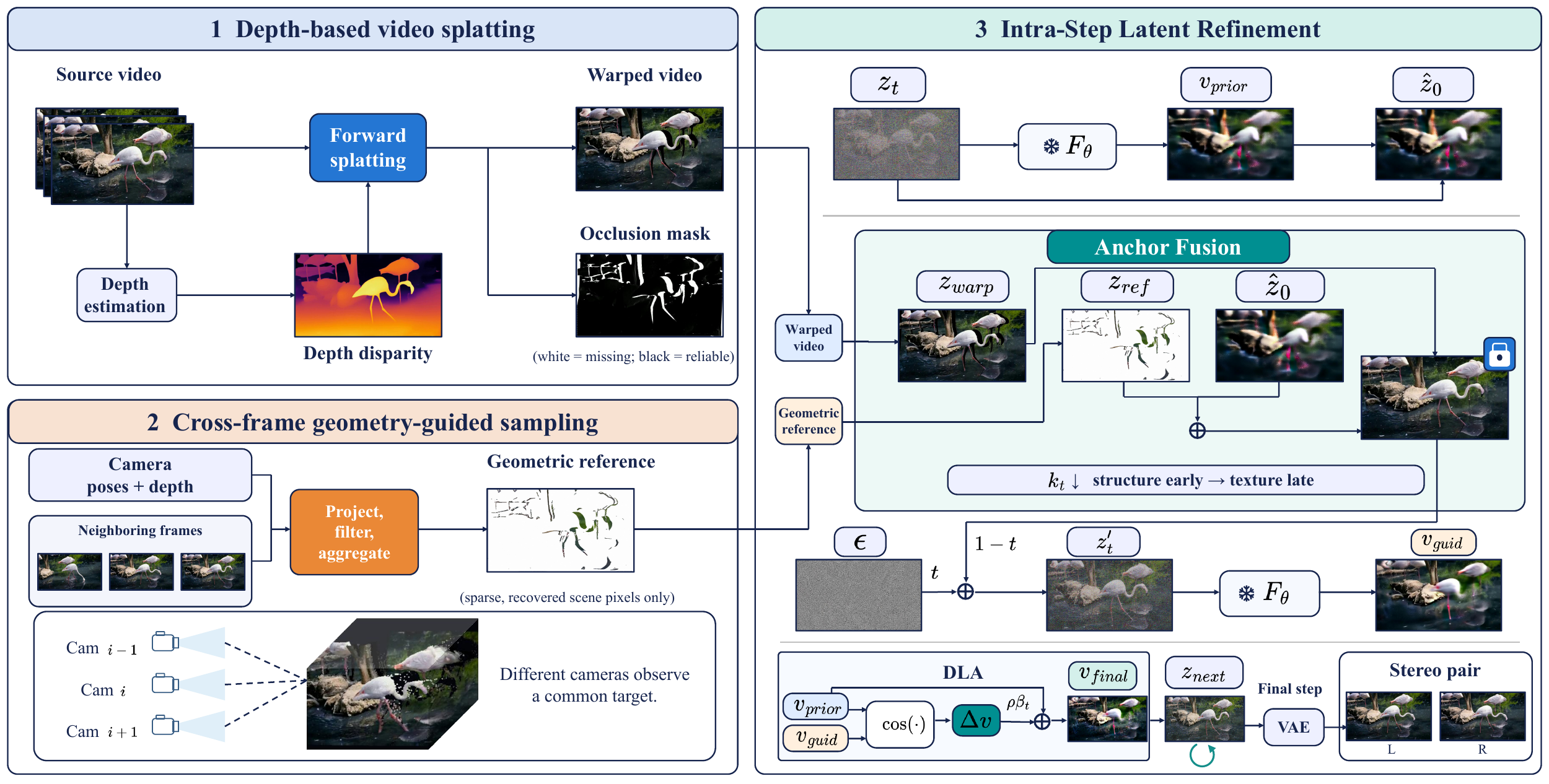}
   \caption{
    Overview of the \methodname\ framework. Our pipeline transforms single-view video into stereoscopic pairs without multi-view fine-tuning. (1) An initial depth-based splatting establishes the rigid stereoscopic layout while identifying disoccluded regions. (2) To resolve these structural ``holes'' without triggering generative hallucinations, Cross-Frame Geometry-Guided Sampling (CFGS) retrieves and aggregates reliable, motion-static pixels across frames, forming a physically grounded reference mask. (3) During flow-matching synthesis, our Intra-Step Latent Refinement dynamically harmonizes these geometric anchors with the diffusion model's pre-trained latent manifold. A Dual-Path Latent Alignment (DLA) mechanism isolates the structural corrections needed, ensuring correct physical geometry without degrading the foundational generative prior.
  }
  \label{fig:overview}
\end{figure*}

\section{Method}
\label{sec:method}

As illustrated in Figure~\ref{fig:overview}, we propose a training-free,
geometry-guided framework for high-fidelity stereo video synthesis.
The central idea is to exploit pixel-level geometric correspondences
across video frames to provide reliable structural references for
stereo generation, while leveraging generative priors to recover
unobserved regions and fine-grained appearance details.

Our framework consists of three stages.
First, Depth-based Video Splatting establishes an initial stereo
layout through depth-guided view warping and identifies disoccluded
regions.
Second, Cross-Frame Geometry-Guided Sampling (CFGS) utilizes
camera poses estimated by VGGT~\citep{wang2025vggt} to establish cross-frame pixel
correspondences and retrieve geometrically consistent reference
pixels from neighboring frames.
These pixel-level references provide explicit scene information
for reconstructing regions missing from the warped view.
Finally, Intra-Step Latent Refinement integrates the geometric
references into the generation process through Spatial-Temporal
Anchor Fusion and Dual-Path Latent Alignment (DLA), improving
structural consistency while preserving visual fidelity.

\subsection{Preliminaries: Flow-Matching}
Our framework is broadly compatible with numerous flow-matching and diffusion backbones (e.g., Wan2.1~\citep{wan2025wan}). In the flow-matching paradigm, the generative process traces a deterministic probability path $z_t$, transforming a noise distribution $z_1 \sim \mathcal{N}(0, \mathbf{I})$ into clean data $z_0$ at $t=0$. A pre-trained network $v_\theta(z_t, t)$ approximates the velocity field directing this flow. During step-by-step inference, the intermediate denoised prediction can be analytically recovered via $\hat{z}_0 = z_t - t \cdot v_\theta(z_t, t)$. This progressive refinement exposes $\hat{z}_0$, allowing us to directly intervene in the latent space and inject explicit physical structures without requiring disruptive model fine-tuning.

\subsection{Depth-based Video Splatting} \label{sec:3.2}
Given a monocular source video $V_L$, we first extract its temporally consistent per-pixel depth $D_L$ to establish the fundamental stereoscopic layout. By computing the corresponding forward disparity map $\Delta$, we apply a \textbf{Parallel Forward Splatting} operation to geometrically project $V_L$ onto the target right-view grid. To robustly resolve ``many-to-one'' mapping ambiguities during warping, we employ a disparity-weighted blending scheme that strictly enforces foreground-over-background occlusion. Specifically, pixels with larger disparity are assigned higher blending weights. The weighting function is defined as
$w = \sqrt{2}^{\text{disp}}$. This essential preprocessing stage yields a structurally rigid warped representation $V_{\text{warp}}$ and isolates the unresolved, disoccluded pixels into a binary mask $M_{\text{occ}}$.

\subsection{Cross-Frame Geometry-Guided Sampling (CFGS)}
\label{sec:3.3}

\begin{figure*}[t]
  
  \centering
  \includegraphics[width=\linewidth]{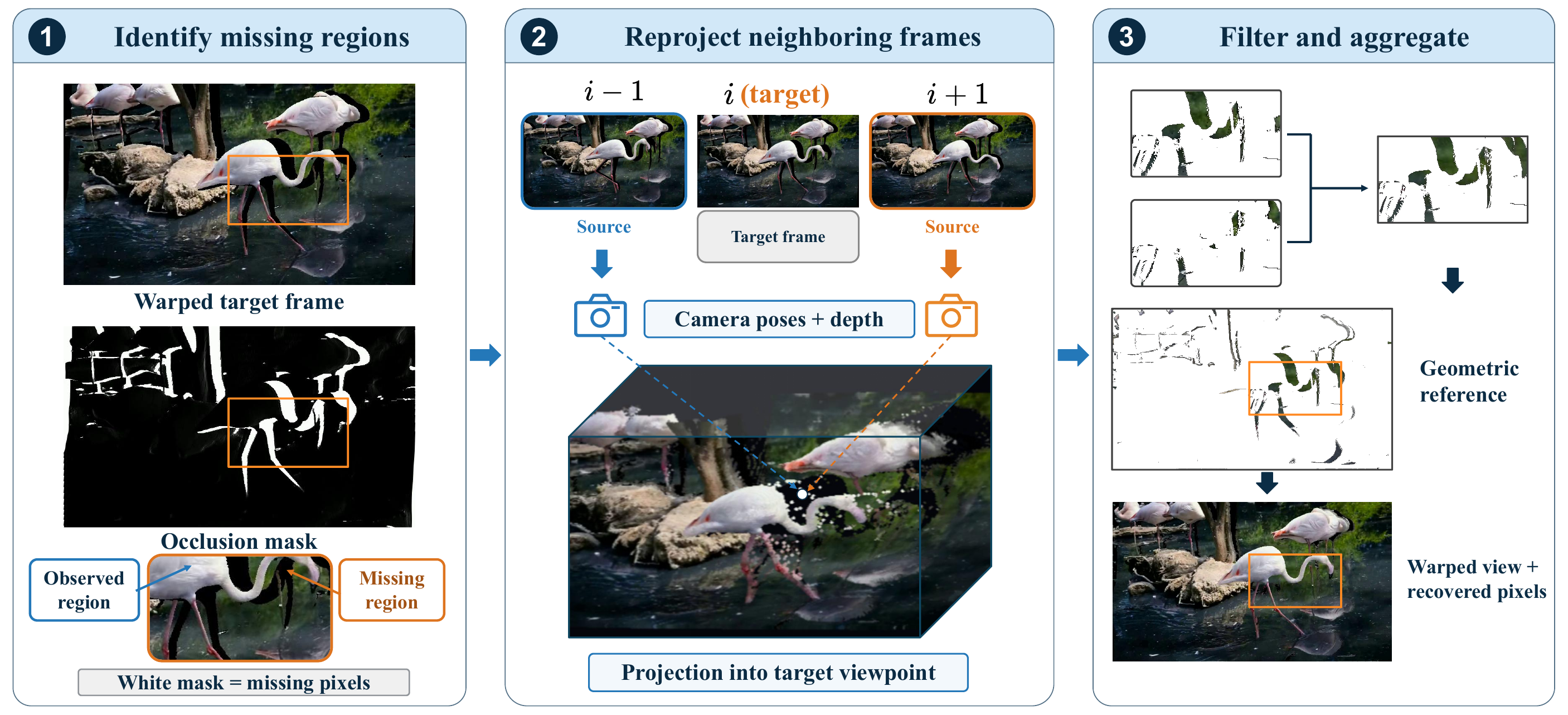}
  \caption{
Overview of Cross-Frame Geometry-Guided Sampling (CFGS).
(1) Given the warped video $V_{\mathrm{warp}}$ and occlusion mask $M_{\mathrm{occ}}$, we identify occluded regions in each frame.
(2) Taking frame i as the target frame, we use camera poses and depth estimated by VGGT to project pixels from frames into the viewpoint of frame i.
(3) Valid reference pixels are selected from the projected frames. These pixels are aggregated to fill the occluded regions of frame i, producing the geometry-filled reference.  % The resulting reference is encoded into $z_{\mathrm{ref}}$ for subsequent Intra-Step Latent Refinement.
  }
  \label{fig:CFGS}
\end{figure*}

As shown in Figure~\ref{fig:CFGS}, the first stage produces
a warped video $V_{\mathrm{warp}}$ and an occlusion mask
$M_{\mathrm{occ}}$. The goal of CFGS is to retrieve
reference pixels from neighboring frames to fill the
missing regions indicated by $M_{\mathrm{occ}}$.

We first employ VGGT~\citep{wang2025vggt} to estimate the camera pose
$\mathbf{P}_i$ for each frame $i$ of the input video.
Based on these camera poses and the depth information,
we establish pixel correspondences between frames
through geometric projection:
\begin{equation}
p_j = \mathcal{W}_{i\rightarrow j}
\left(p;D_i,\mathbf{P}_i,\mathbf{P}_j\right),
\end{equation}
where $p$ denotes a target pixel in frame $i$,
$p_j$ is its projected position in neighboring
frame $j$, and $\mathcal{W}_{i\rightarrow j}$
denotes the cross-frame projection operation.

For each pixel $p$ satisfying
$M_{\mathrm{occ}}(p)=1$, we search neighboring
frames for valid corresponding pixels.
Pixels associated with moving objects are
excluded to avoid inconsistent references.

If a valid correspondence is found, its pixel
value is directly used as a reference.
When multiple valid correspondences are available,
their pixel values are aggregated to construct
the geometry-filled reference:
\begin{equation}
V_{\mathrm{ref}}(p)=
\begin{cases}
\displaystyle
\frac{1}{|\Omega_p|}
\sum_{j\in\Omega_p} V_j(p_j),
& |\Omega_p|>0,\\[8pt]
0, & |\Omega_p|=0,
\end{cases}
\end{equation}
where $\Omega_p$ denotes the set of neighboring
frames providing valid reference pixels for $p$.

The resulting $V_{\mathrm{ref}}$ provides
pixel-level references for the occluded regions,
recovering scene information directly from
neighboring frames rather than relying entirely
on generative inference.

Finally, we encode the geometry-filled reference
into the latent space:
\begin{equation}
z_{\mathrm{ref}}=\mathcal{E}(V_{\mathrm{ref}}),
\end{equation}
where $\mathcal{E}$ denotes the VAE encoder.
The resulting $z_{\mathrm{ref}}$ serves as a
geometric reference for subsequent
Intra-Step Latent Refinement.

\subsection{Intra-Step Latent Refinement} \label{sec:3.4}
To unite the explicit geometric anchors with the flexible generative prior, our framework intervenes dynamically at every denoising step $t$.

\subsubsection{Spatial-Temporal Anchor Fusion and Re-noising}
At each step, we apply a region-aware fusion strategy to physically pin the predicted clean latent $\hat{z}_0$ to our structural anchors:
{\small
  \begin{equation}
\hat{z}_{0, \text{fused}} = (1 - M_{occ}) \odot z_{warp} + M_{occ} \odot \left( k_t z_{ref} + (1 - k_t) \hat{z}_0 \right)
\end{equation}}
where $z_{warp}$ denotes the latent representation of the reliable splatted regions. In the occluded zones, a time-dependent scheduler $k_t$ dynamically balances the cross-frame geometric anchor $z_{ref}$ against the model's generative estimate $\hat{z}_0$. High values in the initial noise stages enforce geometric structure, while the decreasing schedule permits the underlying diffusion prior to synthesize localized, high-frequency textures.

\noindent \textbf{Re-noising.} To re-inject this structurally corrected estimate back onto the deterministic flow trajectory, we compute a modified, forward-noised latent $z'_t$:
{\small
  \begin{equation}
z'_t = (1 - t) \hat{z}_{0, \text{fused}} + t \epsilon, \quad \epsilon \sim \mathcal{N}(0, \mathbf{I})
\end{equation}}

An independent Gaussian noise sample is drawn
at each denoising step to construct $z'_t$.

\subsubsection{Dual-Path Latent Alignment (DLA)} 

Directly following the structurally modified latent $z'_t$
may disrupt the pretrained generative prior and introduce
visual artifacts. To address this, we obtain two velocity
predictions: the prior velocity
$v_{prior}=v_\theta(z_t,t)$ and the geometry-guided
velocity $v_{guid}=v_\theta(z'_t,t)$.
Unlike conventional CFG, these velocities exhibit
substantial directional discrepancies, with cosine
similarities of 0.2--0.6, making direct extrapolation
unstable. Therefore, DLA extracts the component of
$v_{guid}$ orthogonal to $v_{prior}$ to incorporate
geometric corrections while minimizing interference
with the generative prior:

{\small
\begin{equation}
v_{\perp} = v_{guid} -
\frac{\langle v_{guid},v_{prior}\rangle}
{\|v_{prior}\|_2^2+\epsilon}v_{prior},
\end{equation}
}

{\small
\begin{equation}
v_{final} = v_{guid} + \rho\beta_t v_{\perp},
\end{equation}
}

where $\epsilon$ ensures numerical stability. $\rho$ controls the guidance strength and
$\beta_t=\sqrt{1-\alpha_t^2}$ modulates the
orthogonal correction according to the directional
similarity
$\alpha_t=\cos(v_{guid},v_{prior})$.
This formulation enables directional geometric
refinement while reducing direct interference
with the pretrained generative prior.

\section{Experiments}
\label{sec:experiments}

\subsection{Implementation Details}

\noindent \textbf{Architecture and Dependencies.} Our framework is implemented in PyTorch using an NVIDIA A800 GPU. We adopt pre-trained Wan2.1 (I2V-14B)~\citep{wan2025wan} as the core flow-matching generative backbone. For the initial stereoscopic layout, we utilize DepthCrafter~\citep{hu2025depthcrafter} to extract temporally consistent depth.  %During Cross-Frame Geometry-Guided Sampling (CFGS), we employ VGGT~\citep{wang2025vggt} to estimate per-frame camera poses and scene structure.    
%To decouple non-rigid moving objects from the static background, we integrate VGGT4D~\citep{hu2025vggt4d} as the Dynamic-Static Disentanglement Model.

\noindent \textbf{Inference Settings.} We configure the Wan2.1 flow-matching process with 40 linear inference steps. In the Dual-Path Latent Alignment (DLA) module, the cosine-similarity weighting factor $\rho$ is empirically set between \textbf{0.2 and 0.6}. The spatial-temporal anchor fusion weight $k_t$ is set to $\sigma_t/2$. This ensures explicit geometric anchors govern early structural synthesis, while the trajectory smoothly converges onto the unmodified Wan2.1 prior manifold to render high-frequency textures during final denoising steps.

% \begin{table}[t]
% \centering
% \caption{Comparison of existing and our proposed new benchmark.
% The symbol ``--'' indicates that the corresponding
% information is not specified in the original paper.}
% \label{tab:dataset_comparison}

% \small
% \setlength{\tabcolsep}{3pt}
% \renewcommand{\arraystretch}{1.2}

% \begin{tabular*}{\columnwidth}{@{\extracolsep{\fill}}lcccc@{}}
% \toprule
% Methods
% & Videos
% & \shortstack{Frames per\\Video}
% & \cellcolor{red!20}\shortstack{GT Right\\View}
% & Availability \\
% \midrule

% DissolveStereo & 40 & -- & $\times$ & Private \\

% SVG & 24$^\dagger$ & 16 & $\times$ & Private \\

% \textbf{Ours} & \textbf{40} & \textbf{37}
% & $\checkmark$ & Public \\

% \bottomrule
% \end{tabular*}

% \vspace{2pt}
% {\footnotesize
% $^\dagger$ Estimated from the publicly available
% dataset on the SVG project page.
% }

% \end{table}

\begin{table*}[t]
\centering
\caption{Comparison of existing and our proposed new benchmark.
The symbol ``--'' indicates that the corresponding
information is not specified in the original paper.}
\label{tab:dataset_comparison}

\setlength{\tabcolsep}{12pt}

\begin{tabular}{lcccc}
\hline
Methods
& Videos
& \shortstack{Frames per Video}
& \cellcolor{red!20}\shortstack{GT Right View}
& Availability \\
\hline

DissolveStereo
& 40 & -- & $\times$ & Private \\

SVG
& 24$^*$ & 16 & $\times$ & Private \\

\textbf{Ours}
& \textbf{100} & \textbf{37}
& $\checkmark$ & Public \\

\hline
\end{tabular}

\vspace{0.3em}

{\scriptsize
$^*$ Estimated from the publicly available
dataset on the SVG project page.
}

\end{table*}

\subsection{Experimental Setup}

\subsubsection{StereoBench-100: A Novel Benchmark Dataset}
Evaluating stereoscopic video generation remains challenging
due to the subjective nature of 3D perception and the lack of
unified benchmarks. To enable controlled and reproducible
evaluation, we introduce \textbf{StereoBench-100}, a new
benchmark containing 100 high-quality stereo video clips
collected from diverse domains, including movies, games,
animations, and real-world scenes. Each sample contains a
real stereo pair, where the right view serves as the
ground-truth target.
We evaluate reconstruction under controlled geometric
initialization for fair comparison. Specifically, we construct
standardized warped right-view initializations and visibility
masks using stereo correspondences derived from the
ground-truth pairs, and provide identical initializations
to all controllable methods. This protocol isolates
reconstruction capability from differences in depth
estimation and warping pipelines.
Detailed dataset construction, statistics, and examples
are provided in Section~\ref{sec:dataset} of the Appendix.

As shown in Table~\ref{tab:dataset_comparison}, our benchmark
provides three key advantages over existing setups:
(1) \textbf{Broader Domain Diversity}, covering both
digital and real-world content;
(2) \textbf{Controllable Stereoscopic Strength},
enabling evaluation across different disparity levels;
and (3) \textbf{Controlled Full-Reference Evaluation},
using authentic stereo targets and shared geometric
initializations to isolate generative reconstruction
performance from preprocessing differences.

\subsubsection{Metrics}
Our proposed benchmark provides ground-truth right-view videos, enabling evaluation with both full-reference and no-reference metrics, including PSNR, MS-SSIM, LPIPS~\citep{zhang2018unreasonable}, CLIP-F~\citep{sun2023eva} for semantic feature alignment, and MEt3R~\citep{asim2025met3r} with a DINOv2~\citep{oquab2023dinov2} extractor as a proxy for cross-view consistency.

\subsubsection{Baselines}
We evaluate \methodname\ against leading stereo synthesis approaches, including methods with supervised multi-view training, i.e., \textit{StereoCrafter}~\citep{zhao2024stereocrafter} and \textit{M2SVid}~\citep{shvetsova2025m2svid}; training-free methods, i.e., \textit{DissolveStereo}~\citep{shi2026dissolvestereo}, \textit{StereoDiffusion}~\citep{wang2024stereodiffusion}, and \textit{SVG}~\citep{dai2024svg}. 

Due to architectural limitations, StereoDiffusion and DissolveStereo cannot perform pixel-level control of stereoscopic strength based on the provided warped initializations and visibility masks.
For these models, we report only no-reference metrics (CLIP-F and MEt3R) as proxy measures of cross-view consistency. 
\methodname, SVG~\citep{dai2024svg}, M2SVid~\citep{shvetsova2025m2svid}, and StereoCrafter~\citep{zhao2024stereocrafter} receive identical warped videos and visibility masks and are evaluated against the same real right-view ground truth using full-reference metrics. These shared inputs control differences in geometric initialization while allowing comparison of the methods' reconstruction outputs. StereoDiffusion and DissolveStereo are evaluated only with CLIP-F and MEt3R, as described above; their disparity distributions are not directly aligned with those of the controllable methods.

\begin{figure*}[t]
  \centering
  \includegraphics[width=\linewidth]{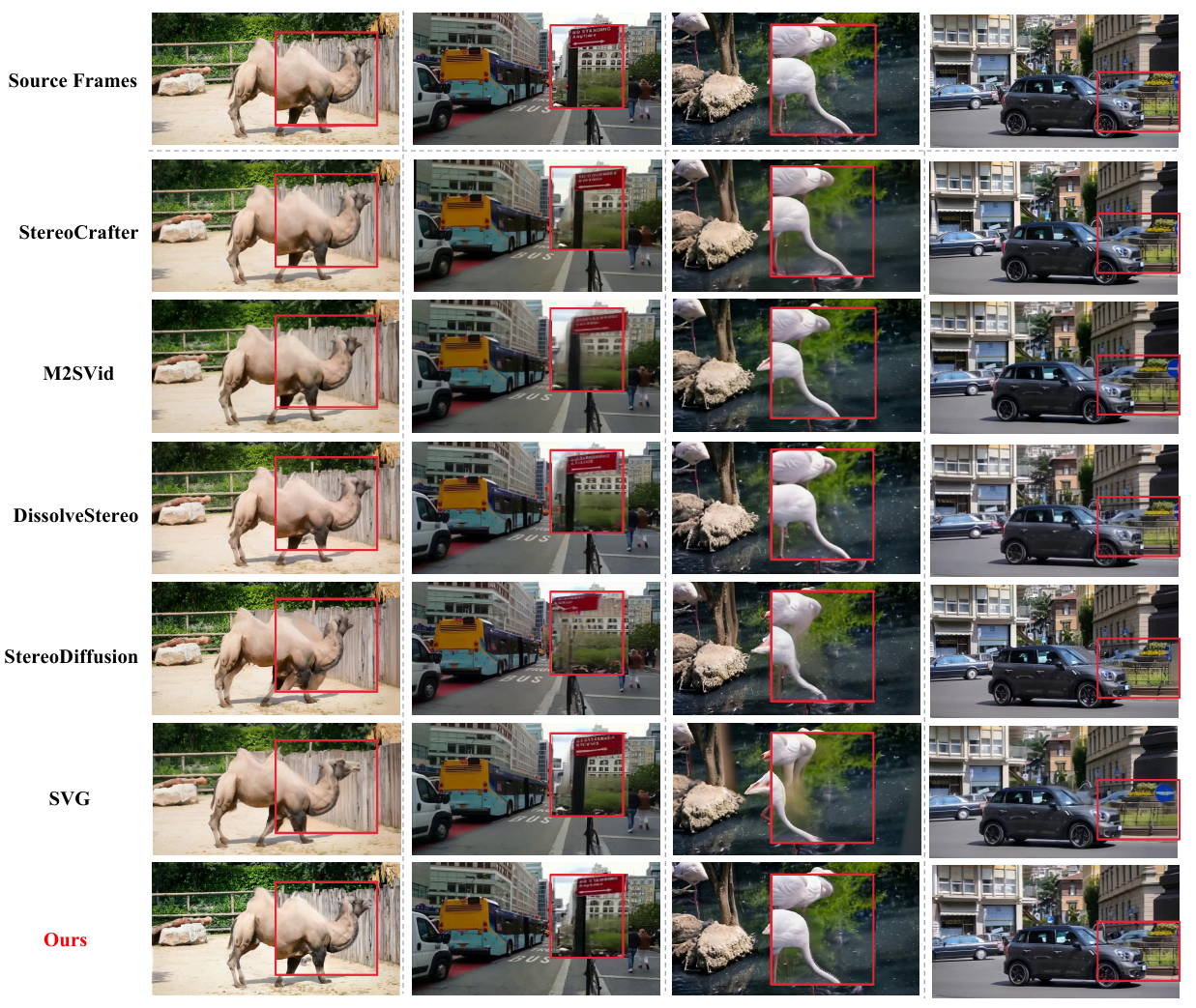}
  \caption{
  Qualitative comparison against state-of-the-art stereo synthesis baselines.  
  }
  \label{fig:qualitative}
\end{figure*}

\subsection{Quantitative Evaluation}
We evaluate all methods on our proposed benchmark.
As shown in Table~\ref{tab:benchmark_result}, \methodname\
achieves the best performance across all evaluation metrics.

Among the methods with full-reference results in
Table~\ref{tab:benchmark_result}, GeoSVS achieves the highest
PSNR (28.88) and MS-SSIM (0.9429) and the lowest LPIPS (0.1276),
indicating superior reconstruction quality and perceptual
similarity to the reference views. SVG obtains 26.95, 0.8734,
and 0.2088, respectively. The corresponding improvements are
1.93 dB in PSNR, 0.0695 in MS-SSIM, and a reduction of 0.0812
in LPIPS, demonstrating more accurate geometric alignment
and fewer visual artifacts. These results are obtained under
the shared geometric initialization in our benchmark.

On cross-view consistency metrics, \methodname\ also achieves
the best CLIP-F (96.77) and MEt3R (4.31), substantially
outperforming both supervised (StereoCrafter and M2SVid)
and training-free baselines, including DissolveStereo,
StereoDiffusion and SVG. Note that StereoDiffusion and
DissolveStereo do not use reference right-view inputs,
resulting in stereo disparity distributions that are not
directly aligned with other controllable methods.
Nevertheless, our method maintains strong geometric
correctness under stricter full-reference evaluation.

\methodname\ also generalizes well across different data
domains. A detailed category-wise analysis is provided
in Section~\ref{sec:category_analysis} of the Appendix.
These results demonstrate that \methodname\
not only excels under conventional no-reference evaluation
but also delivers superior performance when evaluated
against geometrically grounded reference views, validating
its effectiveness in producing both perceptually and
physically consistent stereoscopic videos.

\begin{table*}[t]
\centering
\caption{Quantitative results on the proposed benchmark.}
\label{tab:benchmark_result}

\setlength{\tabcolsep}{12pt}

\begin{tabular}{lccccc}
\hline
Method & PSNR$\uparrow$ & MS-SSIM$\uparrow$
& LPIPS$\downarrow$ & CLIP-F$\uparrow$
& MEt3R$\downarrow$ \\
\hline

StereoCrafter$^\dagger$
& 25.90 & 0.8852 & 0.2279 & 93.70 & 8.17 \\

%     StereoCrafter$^\dagger$ 
%     & 30.85 & 0.8899 & 0.2276 & 93.19 & 7.87 \\

M2SVid$^\dagger$
& 25.44 & 0.8154 & 0.2881 & 91.99 & 9.42 \\

\hline

SVG
& 26.95 & 0.8734 & 0.2088 & 93.90 & 7.26 \\

StereoDiffusion
& - & - & - & 92.18 & 9.05 \\

DissolveStereo
& - & - & - & 93.31 & 8.31 \\

\textbf{Ours}
& \textbf{28.88} & \textbf{0.9429}
& \textbf{0.1276} & \textbf{96.77}
& \textbf{4.31} \\

\hline
\end{tabular}

\vspace{0.3em}

{\scriptsize $^\dagger$ denotes the model trained on stereo data.}

\end{table*}

\subsection{Qualitative Evaluation}

% \begin{figure}[t]
%   \centering
%   \includegraphics[width=\linewidth]{figures/m2svid}
%   \caption{Comparison with M2SVid on our benchmark. M2SVid struggles with test samples outside training distribution, leading to significant structural degradation, such as the disappearance of foreground objects.
%   }
%   \label{fig:m2svid}
% \end{figure}

% \begin{figure}[t]
  
%   \centering
%   \includegraphics[width=\linewidth]{figures/max_disparity}
%   \caption{Results with large stereo disparities. Our method maintains structural consistency and visual quality under large disparity settings, while larger disparities make disocclusion inpainting increasingly challenging.}
%   \label{fig:max_disparity}

\begin{figure}[t]
  \centering

  % ===== Left figure =====
  \begin{minipage}[t]{0.49\linewidth}
    \centering
    \vspace{0pt}
    \includegraphics[width=\linewidth]{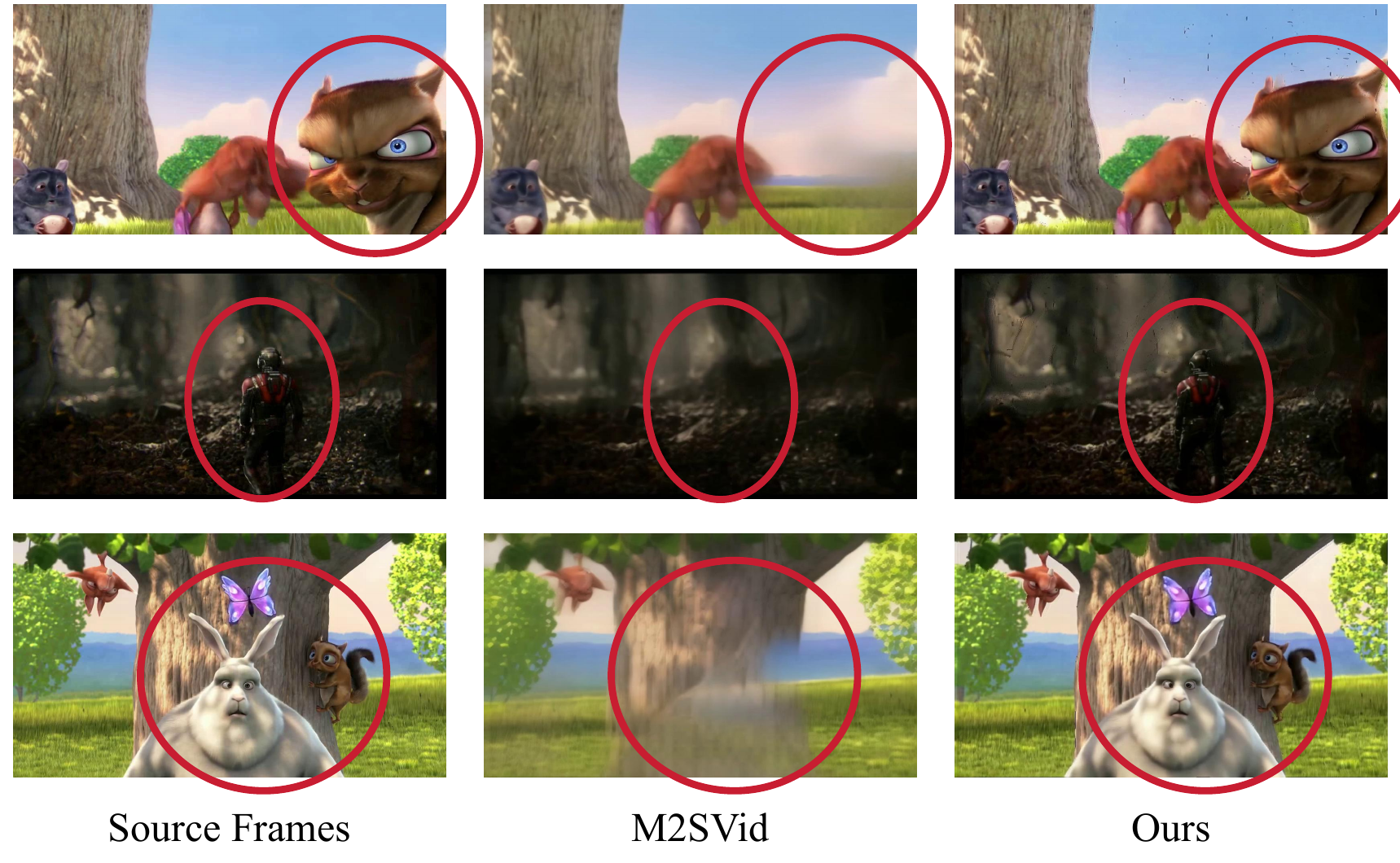}
    \caption{Comparison with M2SVid on our benchmark.
    M2SVid struggles with test samples outside the training
    distribution, leading to significant structural degradation,
    such as the disappearance of foreground objects.}
    \label{fig:m2svid}
  \end{minipage}
  \hfill
  % ===== Right figure =====
  \begin{minipage}[t]{0.49\linewidth}
    \centering
    \vspace{0pt}
    \includegraphics[width=\linewidth]{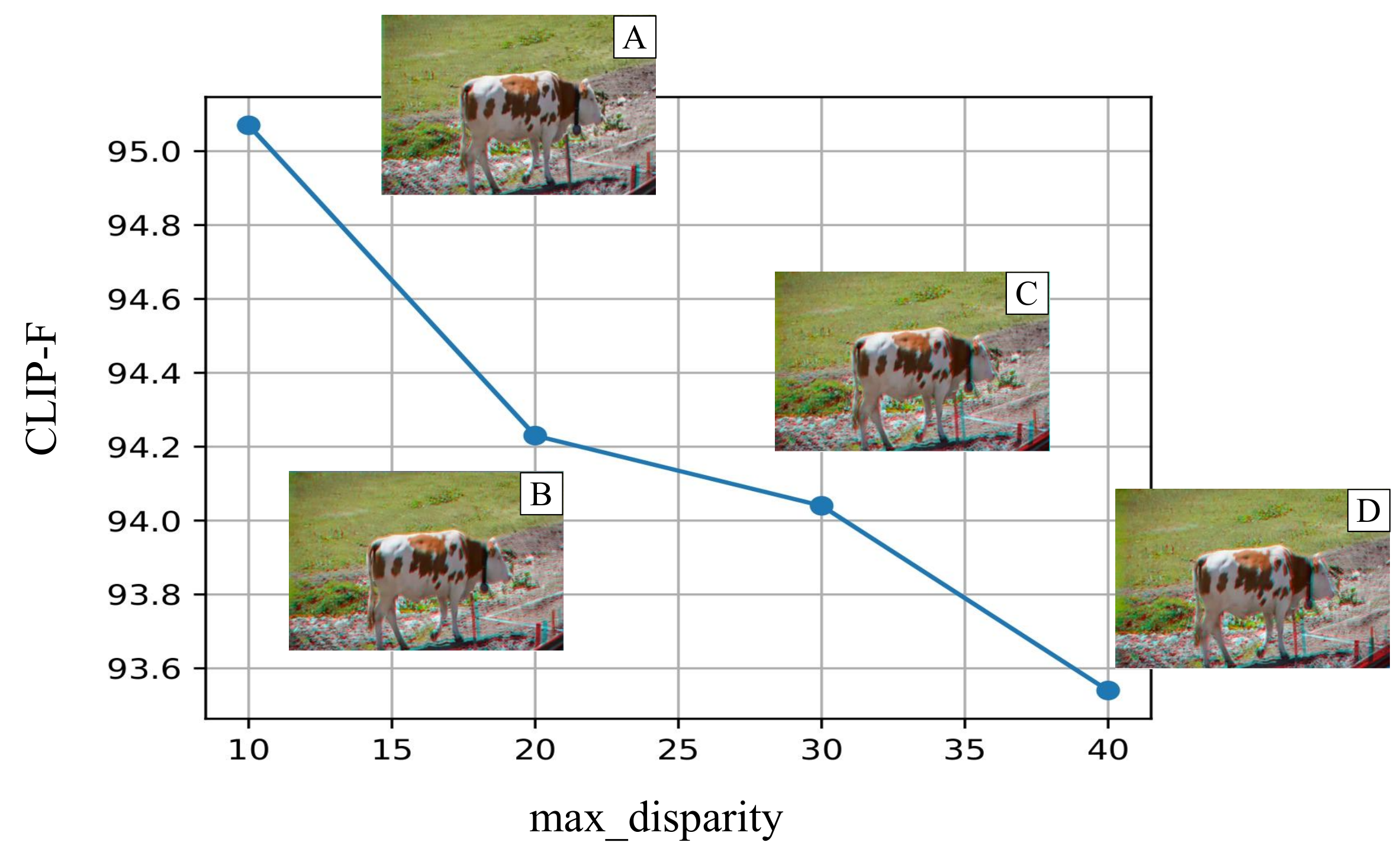}
    \caption{Results with large stereo disparities.
    Our method maintains structural consistency and visual
    quality under large disparity settings, while larger
    disparities make disocclusion inpainting increasingly
    challenging.}
    \label{fig:max_disparity}
  \end{minipage}

\end{figure}

% \textbf{RGB Texture Comparison.}
As shown in Figure~\ref{fig:qualitative}, \methodname\ excels at preserving foundational generative priors while faithfully maintaining complex structural layouts. In contrast, StereoCrafter exhibits noticeable structural instability and frequently generates artifacts in disoccluded zones, stemming from its reliance on basic splatting without robust geometric infilling. Its multi-view fine-tuning additionally introduces general softness and color inconsistencies, degrading original textural crispness. Alternatively, StereoDiffusion's purely implicit latent warping often misinterprets complex spatial arrangements, distorting articulated subjects and producing blurred hallucinations within occlusion boundaries.
M2SVid, though trained on large-scale stereo datasets like Stereo4D~\citep{jin2024stereo4d} and Ego4D~\citep{grauman2022ego4d}, shows limited generalization to cinematic and animated content where motion and style gaps are more pronounced. As shown in Figure~\ref{fig:m2svid}, this results in severe structural degradation, including missing foreground objects. In contrast, our method preserves structural integrity and maintains complete foreground objects.

More detailed RGB texture comparison, red-cyan 3D comparison, and predicted disparity map are provided in Section~\ref{sec:supp_qualitative} of the Appendix. We recommend viewing the supplementary videos, which provide a more intuitive comparison of the dynamic stereo effects among different approaches.

% \begin{figure}[t]
%   \centering
%   \includegraphics[width=\linewidth]{figures/module1}
%   \caption{Ablation of Anchor Fusion scheduler ($k_t$). }
%   % Disabling CFGS ($k_t{=}0$) causes ghosting, while fixed fusion ($k_t{=}1$) yields textureless patches.}
%   % \vspace{-1em}
%   \label{fig:module1}
% \end{figure}

% \begin{figure}[t]
  
%   \centering
%   \includegraphics[width=\linewidth]{figures/module2}
%   \caption{Ablation of DLA intensity ($\rho$). }
%   % Low intensity ($\rho{=}0$) creates blur, while high intensity ($\rho{=}1$) introduces dark artifacts. $\rho {=} 0.2$ performs best.}
%   \label{fig:module2}
% \end{figure}

\begin{figure*}[t]
  \centering

  % ===== Left: Anchor Fusion =====
  \begin{minipage}[t]{0.49\textwidth}
    \centering
    \includegraphics[width=\linewidth]{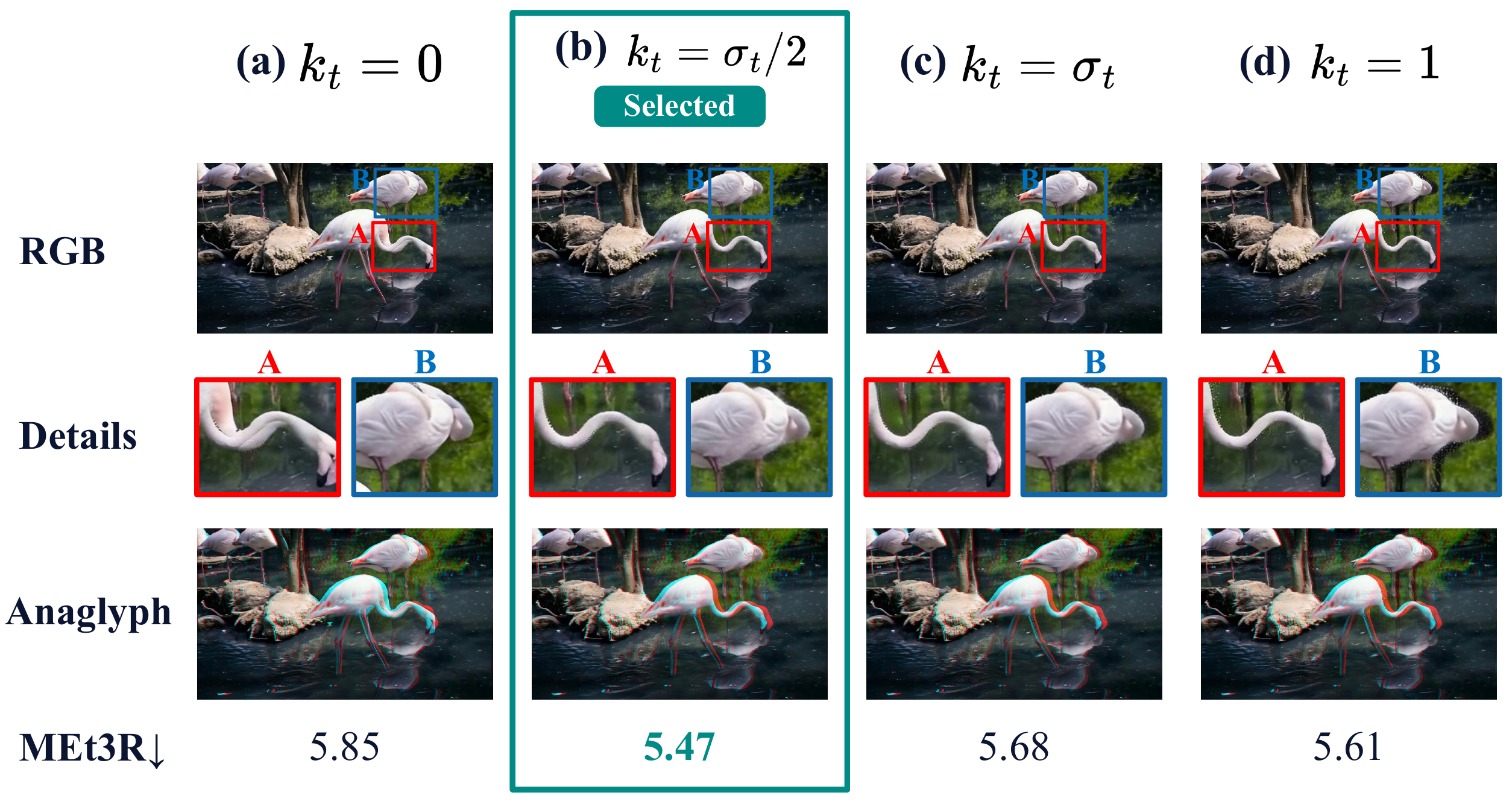}
    \caption{Ablation of Anchor Fusion scheduler ($k_t$).}
    \label{fig:module1}
  \end{minipage}
  \hfill
  % ===== Right: DLA =====
  \begin{minipage}[t]{0.49\textwidth}
    \centering
    \includegraphics[width=\linewidth]{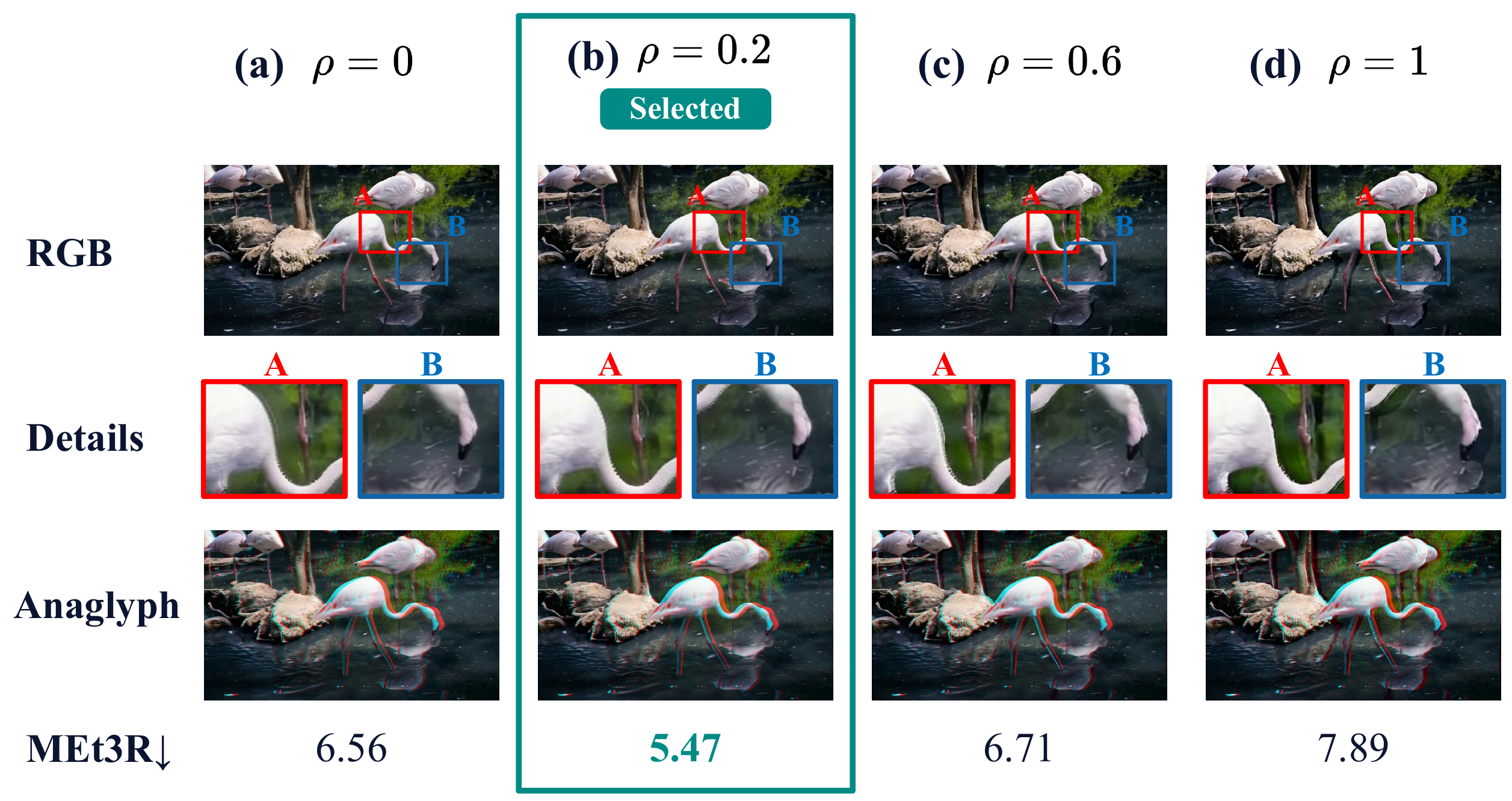}
    \caption{Ablation of DLA intensity ($\rho$).}
    \label{fig:module2}
  \end{minipage}

\end{figure*}

\subsection{Ablation Studies}

We conduct ablation studies to evaluate the contributions of
our core components to visual quality and cross-view consistency.
Unlike the full-reference benchmark evaluation, these ablations
operate solely on monocular input videos, without using any
ground-truth right-view information. All configurations are
evaluated under identical target disparity settings to ensure
fair comparisons. Since ground-truth right views are unavailable
for these settings, we assess cross-view consistency using MEt3R
computed between the input left views and generated right views,
alongside qualitative comparisons. A more detailed analysis of the DLA mechanism is provided in Section~\ref{sec:supp_dla_ablation} of the Appendix.

\noindent\textbf{Spatial-Temporal Anchor Fusion ($k_t$).}
Figure~\ref{fig:module1} demonstrates the necessity of adaptive
geometric anchor scheduling. As shown in the highlighted regions,
the blue box indicates areas without reference pixels, while the
red box indicates regions with available reference pixels.
Without CFGS-based anchor fusion ($k_t=0$), the model lacks
reliable cross-frame geometric guidance and struggles to
reconstruct the correct structure in disoccluded regions,
resulting in artifacts such as duplicated necks and degraded
geometric consistency (MEt3R: 5.85).
In contrast, using a constant anchor throughout all timesteps
($k_t=1.0$) overly constrains the diffusion prior, leading to
incomplete regions and black holes (MEt3R: 5.61).
By dynamically adjusting the fusion weight according to a
decaying noise schedule ($k_t=\sigma_t/2$), our method enforces
geometric structure during early synthesis while gradually
restoring generative flexibility for texture refinement,
achieving the best geometric consistency (MEt3R: 5.47).

\noindent\textbf{Dual-Path Latent Alignment ($\rho$).}
Figure~\ref{fig:module2} isolates the impact of the DLA correction
strength $\rho$. Without DLA velocity correction ($\rho=0$),
the generated view exhibits blurred structures and reduced
cross-view consistency (MEt3R: 6.56).
Conversely, excessive correction ($\rho=1.0$) introduces
pronounced contrast discontinuities between generated textures
and geometrically guided regions, producing dark artifacts
and substantially degrading consistency (MEt3R: 7.89).
A moderate correction strength ($\rho=0.2$) achieves a better
balance between geometric consistency and visual quality,
yielding the lowest MEt3R score of 5.47.

\noindent\textbf{Results with Large Disparities.}
Our method remains robust under large stereo disparities, while existing approaches often suffer from severe structural degradation and unstable inpainting results. As shown in Figure~\ref{fig:max_disparity}, even when the maximum disparity increases to 40, the CLIP-F score only decreases from 95.07 to 93.54, demonstrating the strong geometric robustness and stability of our framework under challenging wide-baseline settings.

\subsection{Limitations}
While our approach significantly improves the efficiency of SVG~\citep{dai2024svg} by avoiding dense spatial-temporal frame-matrix denoising, inference efficiency remains an area for further improvement, particularly at higher resolutions. Future work will explore integrating our approach with more efficient video generation backbones to further enhance scalability. A detailed comparison of inference times is provided in Section~\ref{sec:supp_inference_time} of the Appendix. Additionally, our framework leverages off-the-shelf models, whose imperfections may propagate through the pipeline. To better understand their impact, we quantitatively analyze the resulting errors and characterize their influence boundaries in Section~\ref{sec:supp_error_analysis} of the Appendix.

\section{Conclusion}

We present \methodname, a training-free framework for high-fidelity stereo video synthesis that bridges explicit 3D geometry with the priors of pre-trained video diffusion models. To overcome artifacts from standard 3D warping, our \textbf{Cross-Frame Geometry-Guided Sampling (CFGS)} reconstructs disocclusions using motion-aware geometric anchors. Simultaneously, our \textbf{Dual-Path Latent Alignment (DLA)} integrates these constraints into the generative process via orthogonal projection, enforcing strict epipolar adherence without degrading the foundational model's textural and temporal dynamics. 
In addition, we establish a novel benchmark for stereoscopic video generation with real stereo ground-truth videos and standardized warped references, enabling reproducible evaluation of both perceptual quality and geometric consistency. Extensive experiments on this benchmark demonstrate that \methodname\ surpasses existing baselines in cross-view consistency, structural fidelity, and perceptual quality, offering a better and robust solution for immersive 3D content creation without the need for multi-view fine-tuning.

% Generic preprint references: author-year, alphabetical, unnumbered,
% 10pt Times text with 11pt leading and a 1em hanging indent.
\begingroup
\hypersetup{hidelinks}
\renewcommand{\bibfont}{\normalfont\fontsize{10pt}{11pt}\selectfont}
\setlength{\bibhang}{1em}
\setlength{\bibsep}{4pt plus 1pt minus 1pt}
\bibliographystyle{plainnat}
\bibliography{references}
\endgroup

\clearpage
\appendix
% Appendix-only layout: natural vertical spacing and locally anchored exhibits.
\raggedbottom
\setlength{\textfloatsep}{10pt plus 2pt minus 2pt}
\setlength{\intextsep}{8pt plus 2pt minus 2pt}
\clubpenalty=10000
\widowpenalty=10000
\displaywidowpenalty=10000
\makeatletter
\setlength{\@fptop}{0pt}
\setlength{\@fpsep}{14pt plus 2pt minus 2pt}
\makeatother

\section*{Appendix}

\section{Overall}
This supplementary material is organized into eight sections.
Section~\ref{sec:category_analysis} evaluates cross-category
performance on real-world and human-created videos.
Section~\ref{sec:supp_inference_time} compares preprocessing
costs and video-generation runtimes across different methods
and resolutions.
Section~\ref{sec:dataset} details our stereoscopic video
benchmark, including dataset collection, stereo correspondence
estimation, view warping, and occlusion-mask construction.
Section~\ref{sec:supp_qualitative} presents qualitative
comparisons of stereo disparity and cross-view geometry
.
Section~\ref{sec:supp_error_analysis} examines how geometric
anchor quality affects the synthesis results.
Section~\ref{sec:supp_dla_ablation} analyzes the effect of
Dual-Path Latent Alignment (DLA) by comparing it with direct
velocity blending.
Section~\ref{sec:supp_depth_ablation} investigates the influence
of different depth estimation models.
Section~\ref{sec:supp_flow_matching} explains the flow-matching
and re-noising formulation and provides the detailed sampling
algorithm.

\section{Cross-category performance evaluation}
\label{sec:category_analysis}

Table~\ref{tab:category_comparison} presents a category-wise
evaluation on real-world and human-created videos.
\methodname\ consistently achieves the best performance
across all evaluation metrics in both categories.
Compared with SVG, our method reduces MEt3R from 7.52
to 3.53 on real-world videos and from 6.83 to 5.59 on
human-created videos, demonstrating superior cross-view
geometric consistency. These consistent improvements
highlight the robustness of our approach across diverse
content domains and visual styles.

\section{Inference Time of Different Models}
\label{sec:supp_inference_time}
We evaluate the inference efficiency of various training-free models, including both the preprocessing stage and the video generation stage. Specifically, we report the total runtime as well as the runtime of video synthesis for a fair comparison. As summarized in Table~\ref{tab:runtime_full} and Table~\ref{tab:inference_comparison}, the preprocessing stage mainly consists of geometry-related operations, such as depth estimation and correspondence extraction, while the video generation stage dominates the overall computational cost. All experiments are conducted on a single NVIDIA A800 GPU.

Results show that inference time increases with higher resolution across all methods. Although our method introduces additional geometric processing, the overhead of preprocessing remains relatively small compared with the video synthesis stage. Despite operating at higher resolutions, our method maintains competitive efficiency among training-free approaches, demonstrating a favorable trade-off between generation quality, resolution, and computational cost.

Compared with SVG~\citep{dai2024svg}, our method achieves lower overall runtime. Although both methods require geometry-related preprocessing, SVG performs iterative spatial-temporal denoising over a frame-matrix formulation during generation, requiring repeated interactions across neighboring frames at each diffusion step, which substantially increases computational cost. In contrast, DissolveStereo~\citep{shi2026dissolvestereo} achieves faster inference due to its lightweight latent diffusion backbone, whereas our approach relies on the larger-scale Wan2.1 (I2V-14B) video diffusion model, resulting in higher generation latency despite being training-free.

% \begin{table}[t]
% \centering
% \caption{Inference time comparison of training-free
% stereo video synthesis methods.
% Preprocessing time is excluded.}
% \label{tab:inference_comparison}
% \setlength{\tabcolsep}{4pt}
% \renewcommand{\arraystretch}{1.1}

% \resizebox{\columnwidth}{!}{
% \begin{tabular}{lccc}
% \toprule
% Methods & Frames & Resolution & Time (s) \\
% \midrule
% SVG & 13 & $320\times576$ & 749.93 \\
% DissolveStereo & 13 & $320\times512$ & 104.99 \\
% DissolveStereo & 13 & $576\times1024$ & 344.90 \\
% Ours & 13 & $480\times830$ & 495.02 \\
% Ours & 13 & $720\times1280$ & 1940.48 \\
% \bottomrule
% \end{tabular}
% }

% \end{table}

\begin{table}[H]
\centering
\caption{Cross-category performance evaluation. \methodname\ demonstrates robust generalization across diverse content domains.}
\label{tab:category_comparison}
% \small
\setlength{\tabcolsep}{3pt}
\begin{tabular}{l|cccc|cccc}
\toprule
 & \multicolumn{4}{c|}{Real-world videos} & \multicolumn{4}{c}{Human-created videos} \\
\cline{2-9}
 & StereoCrafter$^\dagger$ & M2SVid$^\dagger$ & SVG & \textbf{Ours} & StereoCrafter$^\dagger$ & M2SVid$^\dagger$ & SVG & \textbf{Ours} \\
\midrule
PSNR$\uparrow$ & 23.85 & 23.73 & 24.79 & \textbf{27.28} & 29.26 & 28.24 & 30.48 & \textbf{31.49} \\
MS-SSIM$\uparrow$ & 0.8624 & 0.7950 & 0.8493 & \textbf{0.9383} & 0.9223 & 0.8487 & 0.9129 & \textbf{0.9504} \\
LPIPS$\downarrow$ & 0.2604 & 0.3049 & 0.2321 & \textbf{0.1300} & 0.1748 & 0.2607 & 0.1710 & \textbf{0.1239} \\
CLIP-F$\uparrow$ & 92.13 & 90.91 & 92.62 & \textbf{96.44} & 96.26 & 93.73 & 96.00 & \textbf{97.33} \\
MEt3R$\downarrow$ & 8.73 & 8.96 & 7.52 & \textbf{3.53} & 7.26 & 10.17 & 6.83 & \textbf{5.59} \\

\bottomrule
\end{tabular}

\end{table}

\begin{table*}[t]
\centering
\caption{Runtime (s) of different modules for image preprocessing. Modules in parentheses indicate specific variants.}
\begin{tabular}{lccc}
\hline
\multicolumn{1}{c}{} & \multicolumn{1}{c}{Depth prediction} & \multicolumn{1}{c}{Depth stabilization} & \multicolumn{1}{c}{Construct frame matrix}  \\
SVG & 9.19 & 3.14 & 16.49 \\
\hline
\multicolumn{1}{c}{} & \multicolumn{1}{c}{Depth prediction} & \multicolumn{1}{c}{Dynamic-Static Disentanglement} & \multicolumn{1}{c}{Geometry-Aided Sampling} \\ 
\multicolumn{1}{c}{} & \multicolumn{1}{c}{--} & \multicolumn{1}{c}{(VGGT4D)} & \multicolumn{1}{c}{(VGGT)} \\
Ours & 19.66 & 13.33 & 21.78 \\ 
\hline
\end{tabular}
\label{tab:runtime_full}

\end{table*}

\begin{table}[t]
\centering
\setlength{\tabcolsep}{18pt}
\caption{Inference time comparison of training-free
stereo video synthesis methods.
Preprocessing time is excluded.}
\begin{tabular}{lccc}
\hline
Methods & Frames & Resolution & Time (s) \\
\hline
SVG            & 13 & $320\times576$  & 749.93 \\
DissolveStereo & 13 & $320\times512$  & 104.99 \\
DissolveStereo & 13 & $576\times1024$ & 344.90 \\
\hline
Ours           & 13 & $480\times830$  & 495.02 \\
Ours           & 13 & $720\times1280$ & 1940.48 \\
\hline
\end{tabular}
\label{tab:inference_comparison}
\end{table}

\section{Dataset Construction and Analysis}
\label{sec:dataset}

To enable controlled, reproducible, and quantitatively rigorous
evaluation, we construct \textbf{StereoBench-100}, a new benchmark
for stereoscopic video generation.
Our dataset consists of 100 stereo video clips collected from
YouTube, covering diverse domains, including movies, games,
animations, and real-world scenes. Each sequence contains
37 frames and exhibits substantial variation in motion, structure,
and visual style.
To analyze semantic diversity, we present a word cloud
visualization in Figure~\ref{fig:word}. The keyword distribution
is relatively balanced, without a dominant category, covering
a wide range of entities (e.g., person, car, animal), environments
(e.g., street, forest, sky), and activities (e.g., driving,
flying, walking). This illustrates the semantic diversity of
the benchmark.

\begin{figure*}[t]
  \centering
  \includegraphics[width=\linewidth]{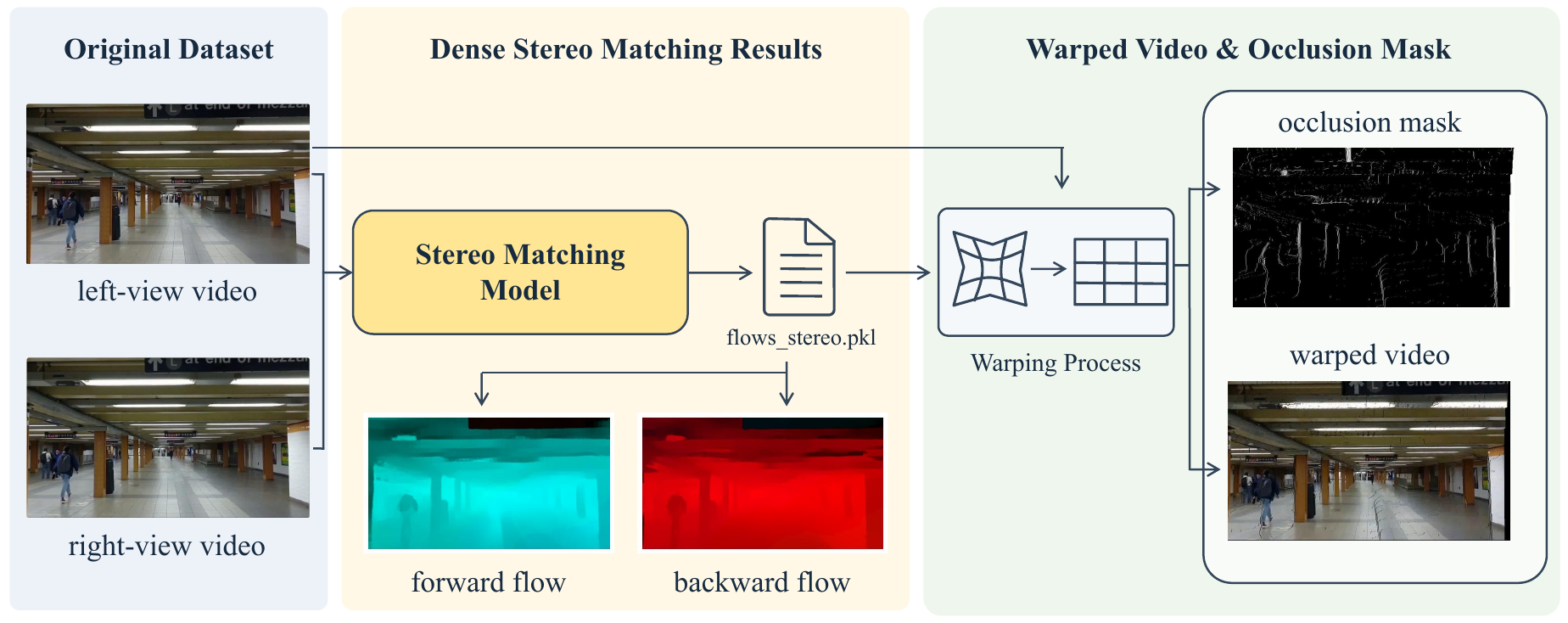}
  \caption{
 Overview of the dataset construction pipeline. Given stereo video pairs, we first estimate dense stereo flow using SEA-RAFT. The flow fields are then used to warp the left view to the right viewpoint via backward sampling. A forward consistency check is applied to generate an occlusion mask, filtering out invalid regions. The resulting warped frames and occlusion masks serve as standardized inputs for stereo synthesis, while the original right-view videos are retained as ground truth for evaluation.
  }
  \label{fig:dataset}
  
\end{figure*}

As illustrated in Figure~\ref{fig:dataset}, synchronized stereo
video pairs are used as input. Dense stereo correspondences
between the left and right views are estimated using
SEA-RAFT~\citep{wang2024sea}, producing a flow field that captures
pixel-wise displacements between views. These flows can be
visualized as color-coded motion maps.
Using the estimated flow, backward warping is applied to
synthesize the right view from the left input. Each pixel in
the target frame samples its value from the left frame
according to the estimated correspondence. To handle occlusions,
a forward-projection-based visibility mask is computed to
identify unreliable regions.
The resulting warped video and its associated mask serve as
standardized geometric initialization for all methods that
accept these inputs, while the original right-view video
serves as the ground-truth target for full-reference evaluation.
This protocol isolates reconstruction capability from
differences in depth estimation and warping pipelines,
enabling controlled and reproducible comparisons.

We provide additional examples from StereoBench-100 to
illustrate its structure and diversity.
As shown in Figure~\ref{fig:dataset_examples}, each sample
consists of four components: a left-view video, the
corresponding ground-truth right-view video, a geometry-based
warped result, and the associated occlusion mask.
The warped results provide a geometry-aligned but incomplete
initialization, while the occlusion masks highlight disoccluded
regions caused by viewpoint changes. These examples cover
both real-world and human-created scenarios (e.g., games,
films, and animations), ranging from urban street scenes
to stylized content.

\begin{figure*}[t]
  \centering
  \includegraphics[width=\linewidth]{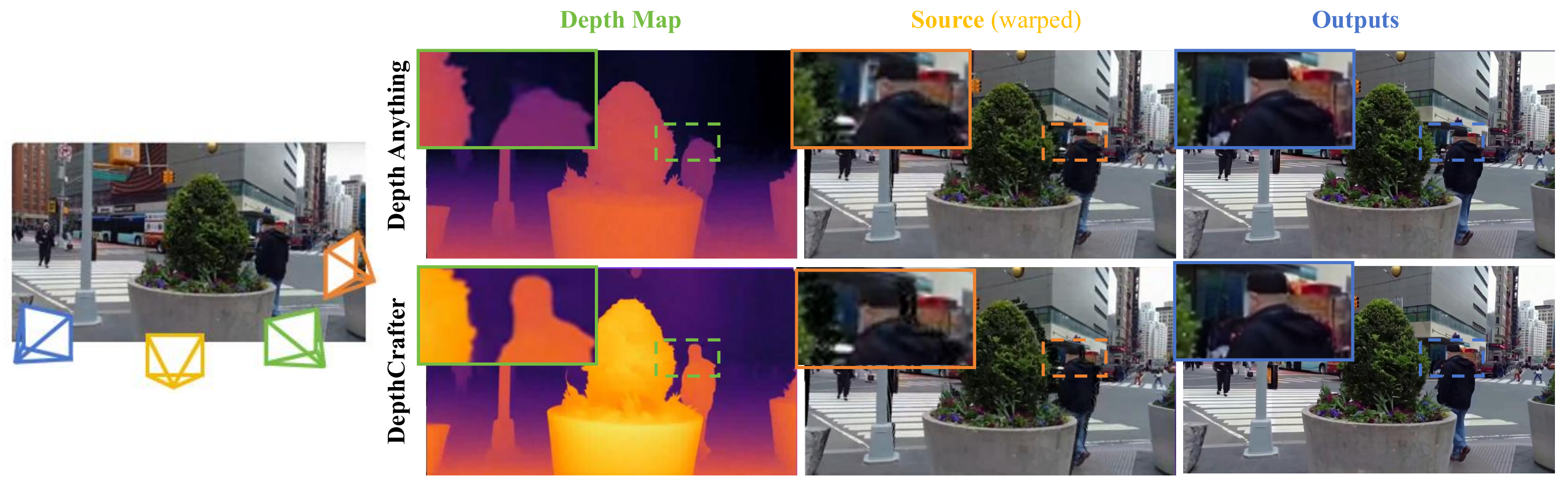}
  \caption{
  Depth-models ablation. Our method leverages the strong generative priors of VDMs to handle imperfect geometric guidance, including depth errors and missing regions caused by warping. This self-correction ability enables robust synthesis under noisy or incomplete geometric inputs while maintaining high-quality results.}
  \label{fig:depth}
  
\end{figure*}

\section{Detailed Qualitative Evaluation}
\label{sec:supp_qualitative}
All qualitative results are generated using the default settings of each method and are presented for visual analysis. Since existing stereo synthesis methods adopt different mechanisms to control stereo strength (e.g., DissolveStereo adjusts the strength through noisy restarts), a unified right-view ground truth comparison is not directly applicable. Instead, we evaluate the generated stereo pairs from multiple perspectives, including RGB texture fidelity, perceived stereo depth, and geometric consistency. Specifically, we provide RGB texture comparisons, red-cyan anaglyph visualizations for stereo strength and view separation, and predicted disparity maps to analyze cross-view geometric alignment and common failure patterns.

\begin{figure}[t]
  \centering

  % ===== Left: Red-cyan 3D comparison =====
  \begin{minipage}[t]{0.49\linewidth}
    \centering
    \vspace{0pt}
    \includegraphics[width=\linewidth]{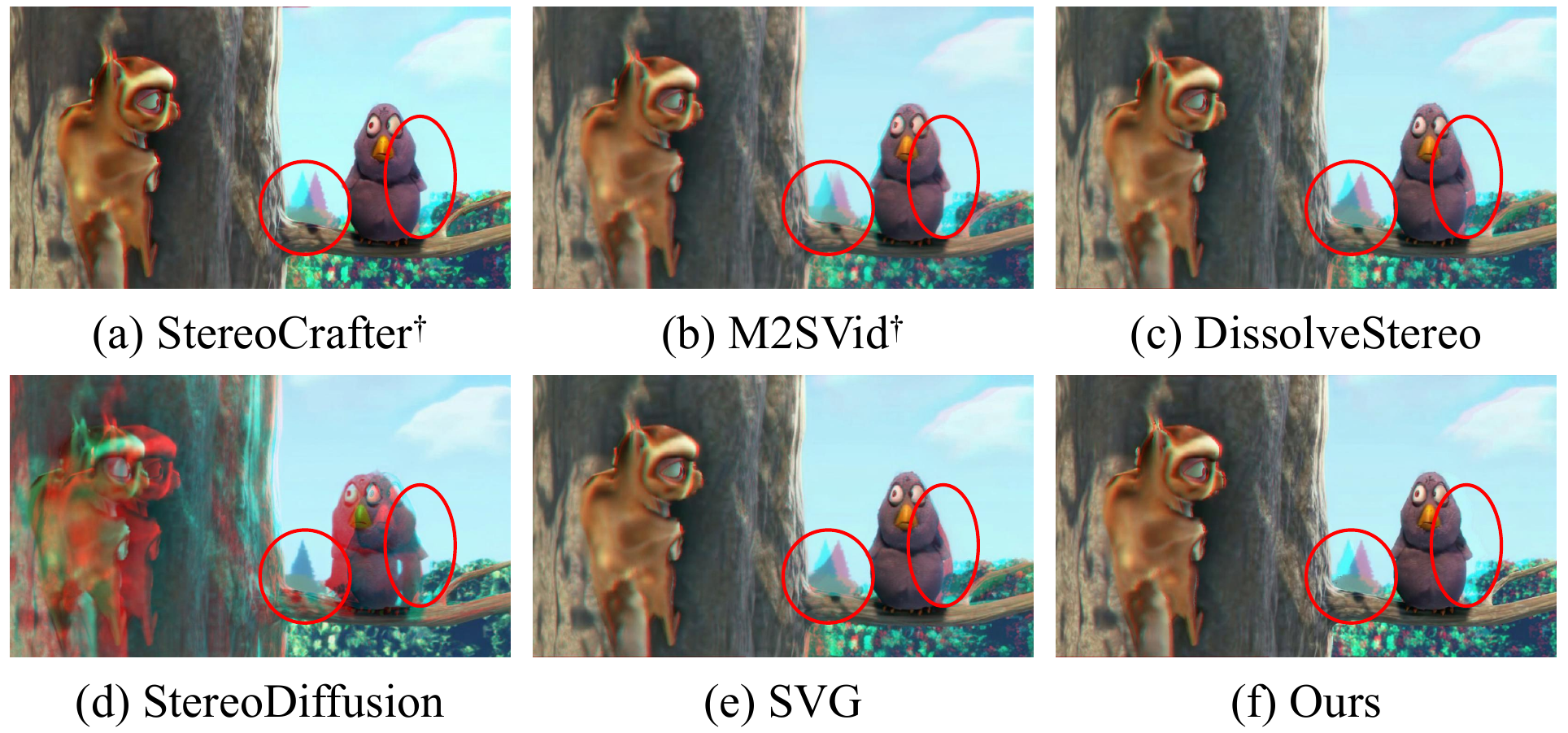}
    \caption{Red-cyan 3D comparison.}
    \label{fig:zero}
  \end{minipage}
  \hfill
  % ===== Right: Disparity comparison =====
  \begin{minipage}[t]{0.49\linewidth}
    \centering
    \vspace{0pt}
    \includegraphics[width=\linewidth]{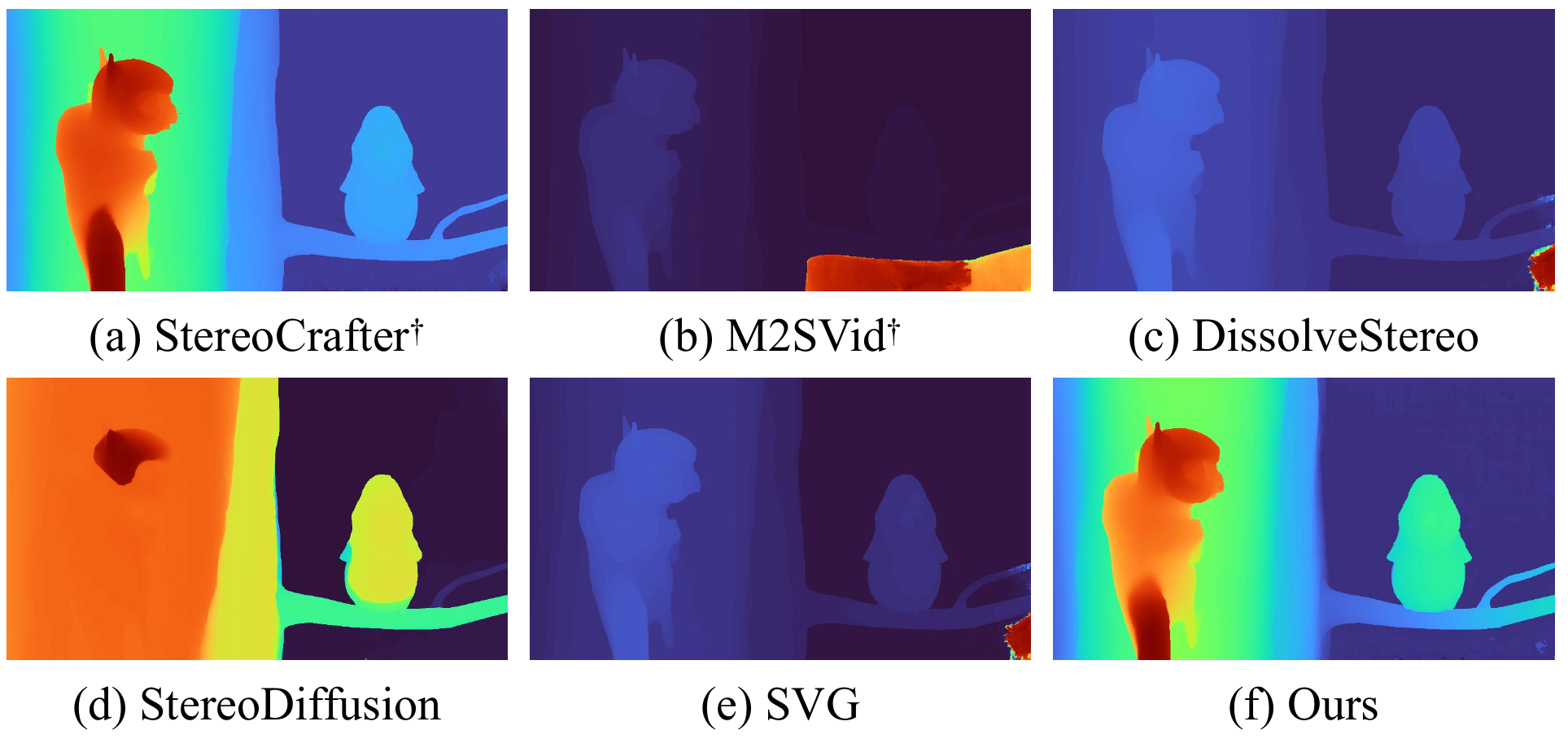}
    \caption{Disparity map comparison.}
    \label{fig:disparity}
  \end{minipage}

\end{figure}

\begin{figure}[t]
  \centering

  % ===== Left: DLA ablation =====
  \begin{minipage}[t]{0.49\linewidth}
    \centering
    \vspace{0pt}
    \includegraphics[width=\linewidth]{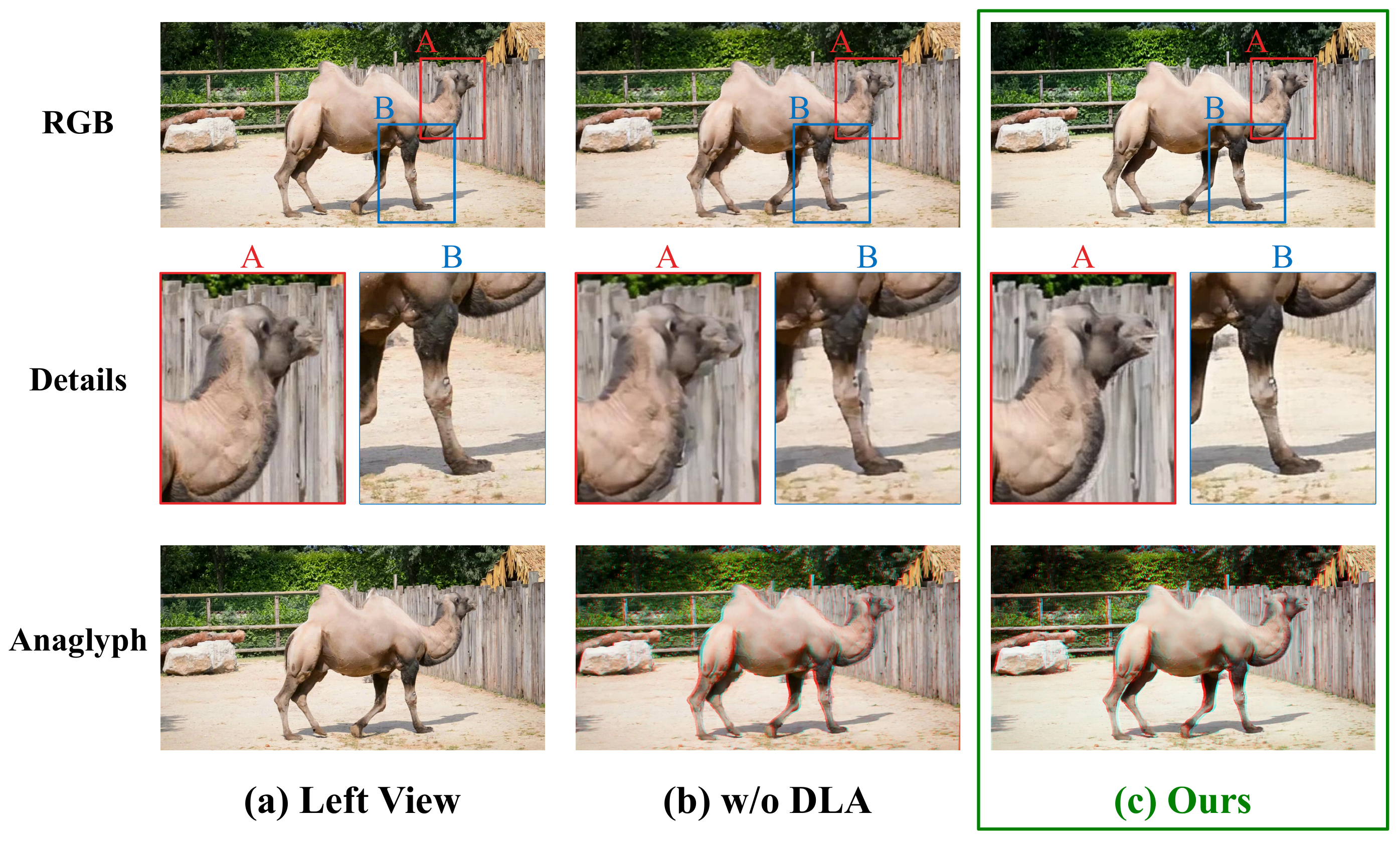}
    \caption{Ablation of Dual-Path Latent Alignment (DLA).}
    \label{fig:dla_ablation}
  \end{minipage}%
  \hfill
  % ===== Right: Word cloud =====
  \begin{minipage}[t]{0.49\linewidth}
    \centering
    \vspace{0pt}
    \includegraphics[width=\linewidth]{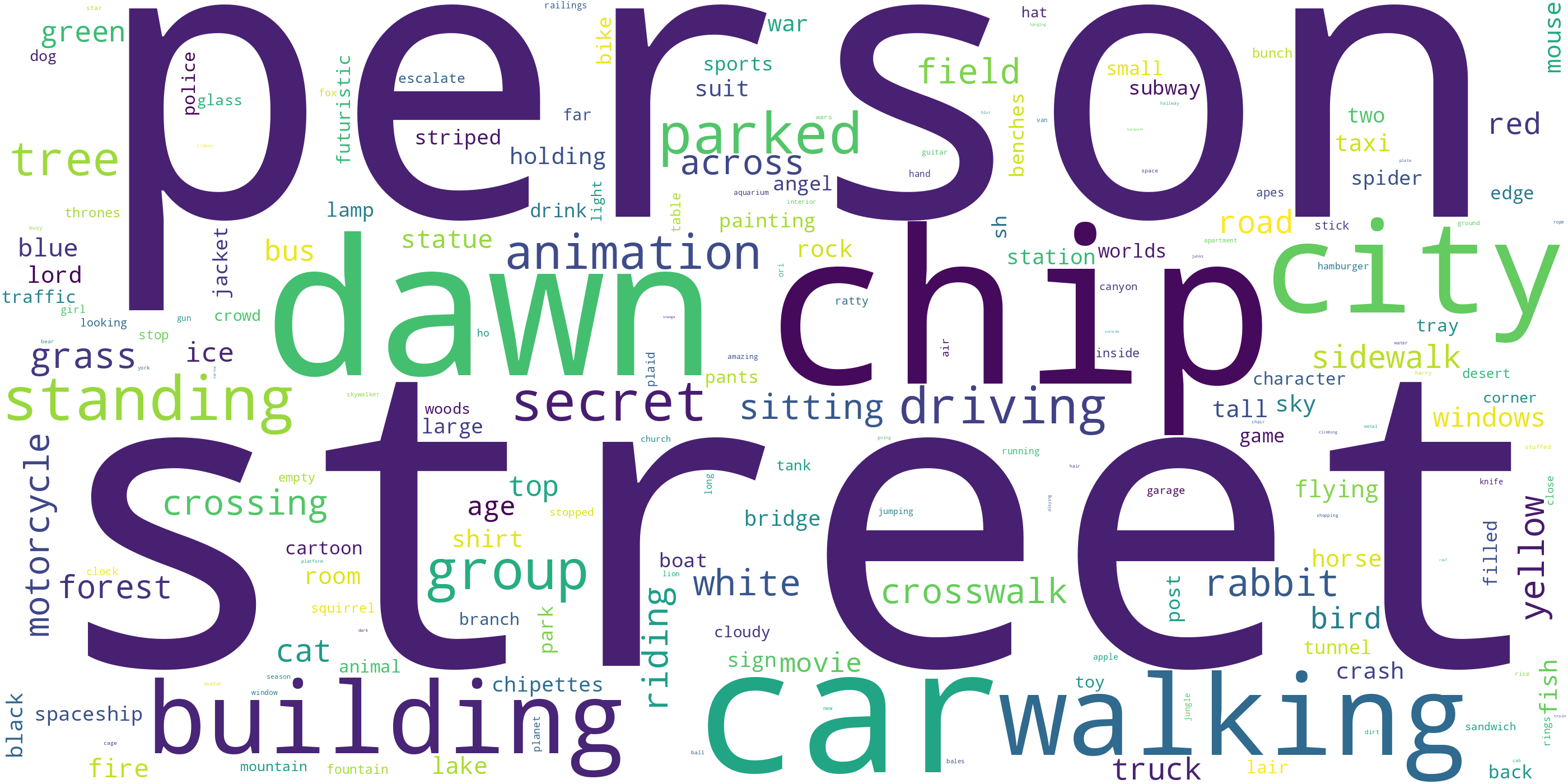}
    \caption{ Word cloud visualization of the dataset. The distribution shows a balanced coverage across different object categories, environments, and activities, highlighting the diversity of the dataset without strong bias. }
    \label{fig:word}
  \end{minipage}

\end{figure}

\begin{figure*}[t]
  \centering
  \includegraphics[width=\linewidth]{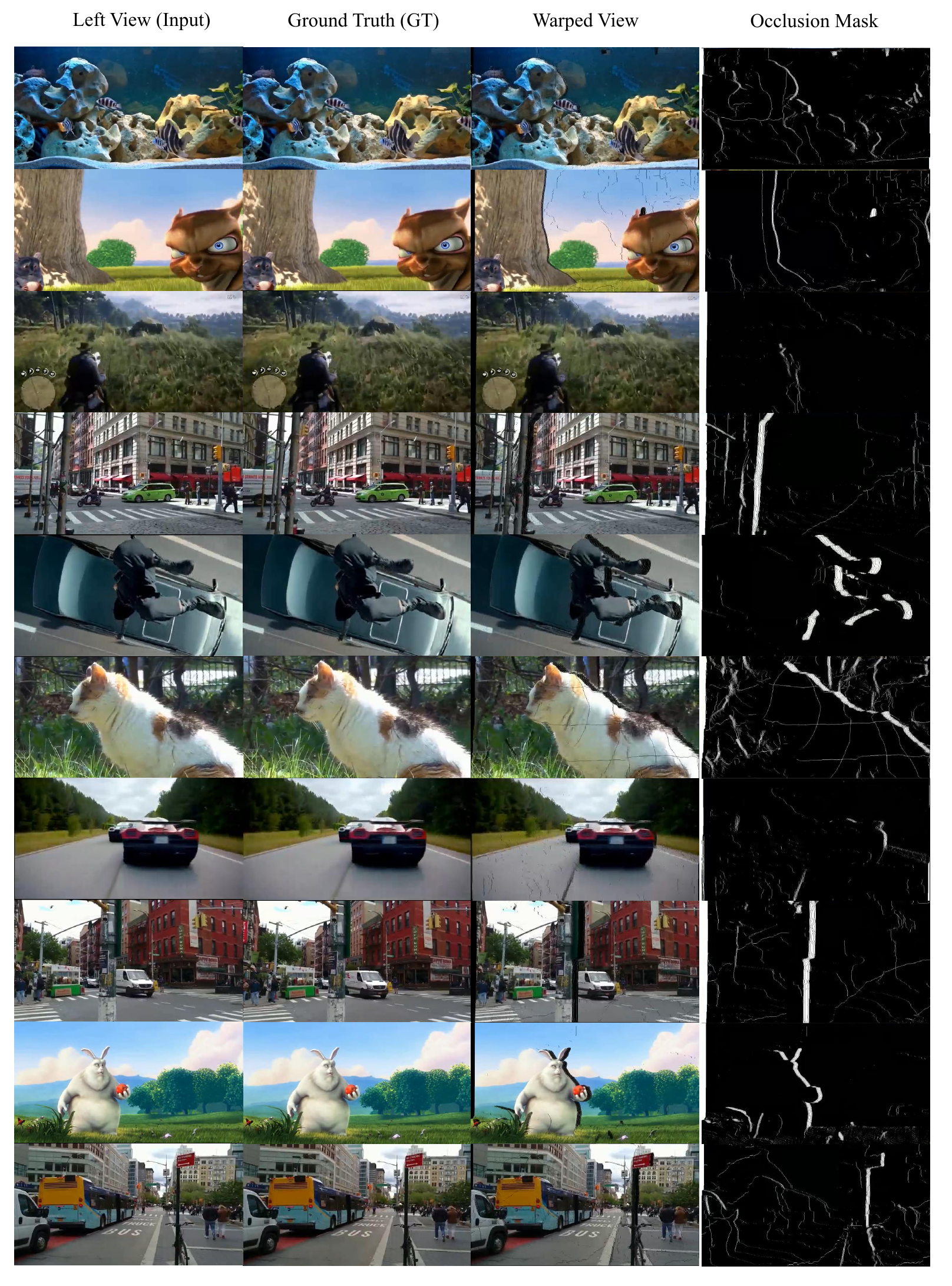}
  \caption{Example samples from StereoBench-100. Each example includes the left-view video, right-view video, warped result, and occlusion mask.}
  \label{fig:dataset_examples}
  
\end{figure*}

\textbf{Red-Cyan 3D Image Comparison.}
Red-cyan anaglyph visualizations expose the magnitude and coherence of generated cross-view parallax. As seen in Figure~\ref{fig:zero}, methods relying solely on implicit regularization, like DissolveStereo, tend to produce weak stereo disparities. Their generated target views remain nearly identical to the source (indicated by the overlap of red and cyan channels), effectively sacrificing perceived depth to avoid structural risk. \methodname\ resolves this by decoupling the stereoscopic layout phase from generative refinement. This explicitly anchors the baseline disparity, ensuring immersive 3D perception across dynamic sequences.

\textbf{Predicted Disparity Map Comparison.}
Finally, to validate the fundamental 3D physical geometry, we visualize disparity maps of the synthesized stereo pairs derived implicitly via FoundationStereo\footnote{\url{https://github.com/NVlabs/FoundationStereo}}~\citep{wen2025foundationstereo}. As shown in Figure~\ref{fig:disparity}, target views generated by baseline methods often result in noisy, structurally inconsistent disparity gradients. These inaccuracies typically manifest as rough object boundaries and conflicting depth planes, which completely break cross-view realism. 
By incorporating geometry-guided latent refinement,
\methodname\ reduces conflicting velocity updates
and promotes more coherent cross-view geometry
throughout the denoising process.
 Consequently, our synthesized videos yield crisp, structurally continuous disparity maps that effectively correspond to the underlying scene geometry, ensuring physical alignment between the stereo views.

% \textbf{Results with Large Disparities.}
% Our method remains robust under large stereo disparities, while existing approaches often suffer from severe structural degradation and unstable inpainting results. As shown in Figure~\ref{fig:max_disparity}, even when the maximum disparity increases to 40, the CLIP-F score only decreases from 95.07 to 93.54, demonstrating the strong geometric robustness and stability of our framework under challenging wide-baseline settings.

% \begin{figure}[t]
%   \centering
%   \includegraphics[width=\linewidth]{figures/zero.pdf}
%   \caption{
%   Red-cyan 3D comparison.}
%   \label{fig:zero}
  
% \end{figure}

% \begin{figure}[t]
%     \centering
%     \includegraphics[width=\linewidth]{figures/dla_ablation}
%     \caption{
%     Ablation of Dual-Path Latent Alignment (DLA).
%     }
%     \label{fig:dla_ablation}
    
% \end{figure}

% \begin{figure}[t]
%   \centering

%   % ===== Left: Red-cyan 3D comparison =====
%   \begin{minipage}[t]{0.49\linewidth}
%     \centering
%     \vspace{0pt}
%     \includegraphics[width=\linewidth]{figures/zero.pdf}
%     \caption{Red-cyan 3D comparison.}
%     \label{fig:zero}
%   \end{minipage}
%   \hfill
%   % ===== Right: DLA ablation =====
%   \begin{minipage}[t]{0.49\linewidth}
%     \centering
%     \vspace{0pt}
%     \includegraphics[width=\linewidth]{figures/dla_ablation}
%     \caption{Ablation of Dual-Path Latent Alignment (DLA).}
%     \label{fig:dla_ablation}
%   \end{minipage}

%   \vspace{-1em}
% \end{figure}

% \begin{figure}[t]
%   \centering

%   % Measure image aspect ratios
%   \sbox{\leftfig}{%
%     \includegraphics[height=1cm]{figures/dla_ablation}}
%   \sbox{\rightfig}{%
%     \includegraphics[height=1cm]{figures/word.png}}

%   % Automatically calculate common height and widths
%   \pgfmathsetlength{\figheight}{
%     (\linewidth-0.5em)*1cm/(\wd\leftfig+\wd\rightfig)
%   }
%   \pgfmathsetlength{\leftwidth}{
%     \figheight*\wd\leftfig/1cm
%   }
%   \pgfmathsetlength{\rightwidth}{
%     \figheight*\wd\rightfig/1cm
%   }

%   % ===== Left: DLA ablation =====
%   \begin{minipage}[t]{\leftwidth}
%     \centering
%     \vspace{0pt}
%     \includegraphics[height=\figheight]{figures/dla_ablation}
%     \caption{Ablation of Dual-Path Latent Alignment (DLA).}
%     \label{fig:dla_ablation}
%   \end{minipage}
%   \hfill
%   % ===== Right: Word cloud =====
%   \begin{minipage}[t]{\rightwidth}
%     \centering
%     \vspace{0pt}
%     \includegraphics[height=\figheight]{figures/word.png}
%     \caption{Word cloud visualization of the dataset.}
%     \label{fig:word}
%   \end{minipage}

% \end{figure}

\begin{table*}[t]
\centering
\caption{Performance comparison under different
sampling point quality levels.}
\label{tab:sampling_quality}

\setlength{\tabcolsep}{12pt}
\renewcommand{\arraystretch}{1.2}

\begin{tabular}{lccccc}
\hline
MAE & PSNR$\uparrow$ & MS-SSIM$\uparrow$
& LPIPS$\downarrow$ & CLIP-F$\uparrow$
& MEt3R$\downarrow$ \\
\hline
48.76 (High) 
& 27.08 & 0.9407 & 0.1298 & \textbf{96.81} & 4.94 \\

37.14 (Medium) 
& 27.78 & 0.9425 & \textbf{0.1218} & 96.74 & 4.07 \\

25.60 (Low) 
& \textbf{31.84} & \textbf{0.9456} 
& 0.1316 & 96.79 & \textbf{3.94} \\
\hline
\end{tabular}

\end{table*}

\section{Error Analysis of Pre-trained Models}
\label{sec:supp_error_analysis}
To analyze how errors from the Visual Geometry Model and the Dynamic-Static Disentanglement Model affect CFGS, we evaluate the quality of sampled geometric anchors under different error levels. The anchor quality is measured by MAE between the sampled points and their corresponding reference regions, where lower MAE represents more accurate geometry estimation and more reliable static-region selection. Table~\ref{tab:sampling_quality} shows that accurate anchors provide stronger geometric constraints and improve stereo consistency, whereas inaccurate anchors caused by depth, pose, or dynamic-static mask errors introduce additional uncertainty during reference sampling, resulting in moderate impact on generation performance. 
These results indicate that CFGS effectively exploits reliable geometric anchors to enhance spatial correspondence and maintain robust generation quality. Meanwhile, the underlying video diffusion model provides strong generative priors that compensate for imperfect geometric guidance and alleviate noisy anchor estimation effects.

\section{Effect of Dual-Path Latent Alignment}
\label{sec:supp_dla_ablation}
To evaluate the effectiveness of DLA, we replace
our alignment mechanism with direct velocity blending:
\begin{equation}
\mathbf{v}_{\mathrm{final}}
=
\mathbf{v}_{\mathrm{guid}}
+
\rho(\mathbf{v}_{\mathrm{guid}}
-\mathbf{v}_{\mathrm{prior}}).
\end{equation}

As shown in Fig.~\ref{fig:dla_ablation},
direct velocity blending produces severe visual
artifacts and fails to establish sufficient
stereoscopic disparity.
Unlike conventional CFG, where the two velocity
predictions are nearly parallel, geometric
conditioning introduces substantial directional
discrepancies, with cosine similarities ranging
from 0.2 to 0.6.

Directly combining these misaligned velocity
fields can substantially perturb the sampling
trajectory, leading to unstable generation
and ineffective viewpoint transformation.

Consequently, the synthesized right view often
remains close to the input left view rather than
exhibiting the expected geometric displacement.
Interestingly, such degenerate results may still
obtain favorable cross-view consistency scores,
as the nearly identical views exhibit strong
appearance agreement despite lacking valid
stereoscopic disparity.
In contrast, DLA mitigates the interference
between the two velocity directions, enabling
stable synthesis with more faithful target-view
geometry and fewer visual artifacts.

\section{Ablation on Depth Estimation Models}
\label{sec:supp_depth_ablation}
Our framework relies on depth-based geometric guidance, where the quality of the estimated depth plays an important role in the subsequent synthesis process. 
To evaluate the influence of depth estimation, we compare two representative depth models, DepthCrafter~\citep{hu2025depthcrafter} and Depth Anything V2~\citep{yang2024depth}, as shown in Figure~\ref{fig:depth}. 
While both estimators provide meaningful geometric structures for our framework, DepthCrafter produces more temporally stable depth maps with fewer frame-to-frame fluctuations, resulting in more consistent view synthesis results. This experiment demonstrates that our framework is flexible to different depth estimation methods and can effectively exploit high-quality temporal depth priors to improve the final generation quality.

\section{Flow Matching Integration and Re-noising Schedule}
\label{sec:supp_flow_matching}
In addition to the forward process described above, it is useful to clarify how the re-noising or integration schedule in Flow Matching relates to the underlying ODE/SDE formulation used during inference, as well as how the latent variable $z'_t$ is defined along this trajectory. In diffusion models, the forward process specifies a noise schedule $(\alpha_t, \sigma_t)$ that gradually interpolates between the data distribution and a simple prior:
\begin{equation}
z_t = \alpha_t\,x_0 + \sigma_t\,\epsilon,\quad 
\epsilon \sim \mathcal{N}(0,I),\quad t\in[0,T],
\label{eq:general_fwd}
\end{equation}
where $\alpha_t$ decreases and $\sigma_t$ increases over time. The generative dynamics can be expressed either as a reverse-time SDE or as a deterministic probability flow ODE. The ODE formulation produces a continuous trajectory whose numerical solution requires discretizing $(\alpha_t,\sigma_t)$ and evaluating the score function or denoiser at each timestep.

In Flow Matching, the forward interpolation follows a linear path between the data $x_0$ and the noise variable $\epsilon$:
\begin{equation}
z_t = (1-t)\,x_0 + t\,\epsilon,\quad 
t\in[0,1],\quad 
\epsilon\sim\mathcal{N}(0,I),
\label{eq:fm_linear}
\end{equation}
which corresponds to the schedule
\begin{equation}
\alpha_t = 1-t,\qquad \sigma_t = t.
\label{eq:fm_schedule}
\end{equation}

Under this schedule, the drift and diffusion coefficients derived from the general formulation become
\begin{equation}
f_{\mathrm{FM}}(t)=\frac{d\log(1-t)}{dt}=-\frac{1}{1-t},\qquad 
g^2_{\mathrm{FM}}(t)=\frac{2t}{1-t},
\label{eq:fm_coeffs}
\end{equation}
Substituting these terms into the probability flow ODE and assuming the ideal condition $\epsilon_\theta(z_t,t)=\epsilon$ yields
\begin{equation}
\frac{dz_t}{dt} = \epsilon - x_0.
\label{eq:fm_dynamics}
\end{equation}

This vector field matches the time derivative of the linear interpolation defined in Eq.~\ref{eq:fm_linear}. Flow Matching therefore defines a deterministic ODE
\begin{equation}
\frac{dz}{dt} = u_\theta(z_t,t),
\label{eq:fm_ode}
\end{equation}
% where the neural network $u_\theta$ learns to approximate the velocity field $\epsilon - x_0$ along the interpolation trajectory. Unlike reverse-time SDE solvers that introduce newly sampled noise at every step, integration under the Flow Matching schedule begins from a fixed realization of the initial noise and evolves deterministically according to Eq.~\ref{eq:fm_ode}. From this viewpoint, the re-noising schedule is implicitly defined by the construction of $z_t$ in Eq.~\ref{eq:fm_linear} and Eq.~\ref{eq:fm_schedule}. In practice, optional re-noising may be applied as a heuristic perturbation during integration to improve robustness. The latent variable $z'_t$ at each discrete integration step is obtained by numerically integrating the ODE defined by the learned vector field.

% For reproducibility, the inference procedure with optional re-noising is summarized in Algorithm~\ref{alg:cfgs_sampling}. The pseudocode describes the full generation process, where the intermediate latent variable $z'_t$ denotes the updated latent state after each integration step.
where the neural network $u_\theta$ learns to approximate the
velocity field $\epsilon - x_0$ along the interpolation trajectory.
Unlike reverse-time SDE solvers, standard Flow Matching inference
evolves deterministically from an initial noise sample by
integrating the learned velocity field according to
Eq.~\ref{eq:fm_ode}.
Under the linear interpolation defined in
Eq.~\ref{eq:fm_linear} and Eq.~\ref{eq:fm_schedule},
we incorporate geometric guidance through an explicit
re-noising operation.
Specifically, at each timestep $t$, the geometry-fused clean
latent estimate $\hat{z}_{0,\mathrm{fused}}$ is re-noised to
construct a modified latent $z'_t$:
\begin{equation}
z'_t = (1-t)\hat{z}_{0,\mathrm{fused}} + t\epsilon,
\quad \epsilon \sim \mathcal{N}(0,\mathbf{I}).
\end{equation}
The modified latent $z'_t$ is used to predict the
geometry-guided velocity $v_{\mathrm{guid}}$,
while the original latent $z_t$ provides the prior
velocity $v_{\mathrm{prior}}$.
These two predictions are combined through
Dual-Path Latent Alignment (DLA) to obtain
the final velocity $v_{\mathrm{final}}$.

For reproducibility, the complete inference procedure is
summarized in Algorithm~\ref{alg:cfgs_sampling}.
Importantly, $z'_t$ denotes the intermediate
geometry-guided latent constructed through re-noising,
rather than the state obtained after ODE integration.
The numerical solver uses $v_{\mathrm{final}}$
to update the original latent state from $z_t$
to $z_{t-\Delta t}$, which is then used in the
subsequent sampling step.

\begin{algorithm}[H]

% \hrule
% \vspace{2pt}

\captionof{algorithm}{CFGS-guided Flow-Matching Sampling}
% \vspace{2pt}
% \hrule

% \begin{algorithm}[h]
% \caption{CFGS-guided Flow-Matching Sampling with Intra-Step Latent Refinement}
\label{alg:cfgs_sampling}
\begin{algorithmic}[1]
\linespread{0.92}\selectfont

\REQUIRE Source video $V_L$, text prompt $c$, sampling steps $K$

\STATE Estimate depth $D_L$ and compute disparity $\Delta$
\STATE Perform forward splatting to obtain warped video $V_{warp}$ and occlusion mask $M_{occ}$

\STATE Estimate camera poses $\mathbf{P}_i$ and dynamic mask $M_{dyn}$

\FOR{each frame $i$}
    \STATE Construct reference set $\Omega_p$ using geometric projection and $M_{dyn}$
    \STATE Compute geometry-filled reference $V_{ref}$ and validity mask $M_{ref}$
\ENDFOR

\STATE Encode geometry anchor $z_{ref} = \mathcal{E}(V_{ref})$
\STATE Encode warped video latent $z_{warp}$

\STATE Sample initial noise $z_1 \sim \mathcal{N}(0,I)$
\STATE $z_t \leftarrow z_1$

\FOR{$k = K, K-1, ..., 1$}

    \STATE $t \leftarrow k/K$

    \STATE Predict prior velocity
    \[
    v_{prior} = v_\theta(z_t, t)
    \]

    \STATE Recover clean prediction
    \[
    \hat{z}_0 = z_t - t\,v_{prior}
    \]

    \STATE Spatial-temporal anchor fusion
    \[
    \hat{z}_{0,fused} =
    (1-M_{occ}) \odot z_{warp}
    + M_{occ} \odot (k_t z_{ref} + (1-k_t)\hat{z}_0)
    \]

    \STATE Re-noise fused latent
    \[
    z'_t = (1-t)\hat{z}_{0,fused} + t\epsilon, \quad
    \epsilon \sim \mathcal{N}(0,I)
    \]

    \STATE Query guided velocity
    \[
    v_{guid} = v_\theta(z'_t,t)
    \]

    \STATE Dual-path latent alignment
    \[
    v_\perp =
    v_{guid}
    -
    \frac{
    \langle v_{guid},v_{prior}\rangle
    }{
    \|v_{prior}\|_2^2+\varepsilon
    }
    v_{prior}
    \]

    \STATE $\alpha_t = \cos(v_{guid},v_{prior}),
    \quad \beta_t = \sqrt{1-\alpha_t^2}$
    
    \STATE $v_{final} = v_{guid} + \rho\beta_t v_\perp$

    \STATE Update latent via scheduler
    \[
    z_{t-\Delta t} = \text{SolverStep}(z_t, v_{final})
    \]

    \STATE $z_t \leftarrow z_{t-\Delta t}$

\ENDFOR

\STATE Decode final latent to video
\[
V_R = \mathcal{D}(z_0)
\]

\RETURN stereoscopic video $V_R$

\end{algorithmic}

% \hrule
\end{algorithm}
% \end{center}

\end{document}